\documentclass{article} % For LaTeX2e
\usepackage{iclr2027_conference,times}

\usepackage{amsmath,amsfonts,bm}

\def\eqref#1{equation~\ref{#1}}
\def\1{\bm{1}}

\DeclareMathAlphabet{\mathsfit}{\encodingdefault}{\sfdefault}{m}{sl}
\SetMathAlphabet{\mathsfit}{bold}{\encodingdefault}{\sfdefault}{bx}{n}

\usepackage{hyperref}
\usepackage{url}
\usepackage{amsthm}
\newtheorem{proposition}{Proposition}

\usepackage{booktabs,multirow,tabularx,bm,pifont}
\usepackage{xcolor,colortbl}
\usepackage{adjustbox,threeparttable}
\usepackage{algorithm}
\usepackage{algpseudocode}

\definecolor{BestGreen}{RGB}{226,243,225}
\definecolor{SecondGreen}{RGB}{242,250,243}

\providecommand{\tsbest}[1]{}
\providecommand{\tssecond}[1]{}

\renewcommand{\tsbest}[1]{%
  \cellcolor{BestGreen}\textbf{#1}}

\renewcommand{\tssecond}[1]{%
  \cellcolor{SecondGreen}#1}

\definecolor{BestGreen}{RGB}{226,243,225}
\definecolor{SecondGreen}{RGB}{242,250,243}

\definecolor{revisionred}{RGB}{0,0,0}

\newcolumntype{Y}{>{\centering\arraybackslash}X}

\newcommand{\tsnum}[2]{%
  \mbox{\ensuremath{#1\!\times\!10^{#2}}}}

\newcommand{\tsbestnum}[2]{%
  \cellcolor{BestGreen}%
  \mbox{\ensuremath{\bm{#1\!\times\!10^{#2}}}}}

\newcommand{\tssecondnum}[2]{%
  \cellcolor{SecondGreen}\tsnum{#1}{#2}}

\newcommand{\tsyes}{\ding{51}}
\newcommand{\tsno}{\ding{55}}

\usepackage{xcolor}
\usepackage{hyperref}

\definecolor{citeblue}{RGB}{0,112,192}

\hypersetup{
    colorlinks=true,
    citecolor=citeblue,  % 参考文献引用：蓝色
    linkcolor=black,     % 章节、公式、图表引用：黑色
    urlcolor=citeblue    % 网址链接：蓝色
}

\usepackage{graphicx}
\usepackage{wrapfig}
\title{TrajScale-VLA: Trajectory Aligned Scale Autoregressive Action Generation for Vision-Language-Action Models}

\author{%
  \parbox[t]{\dimexpr\textwidth-2\tabcolsep\relax}{%
    \centering\normalfont
    \textbf{Feihong Zhang$^{1,\dagger}$, Yinuo Wang$^{2,\dagger}$,
    Shiqi Liu$^{1,\dagger}$, Zeyu He$^{1,\dagger}$, Maanping Shao$^{3}$,}\\
    \textbf{Guojian Zhan$^{1}$, Zuxing Lu$^{4}$,
    Jiang WU$^{5}$, Letian Tao$^{1}$, Tianyi Zhang$^{1}$,}\\
    \textbf{Tianze Zhu$^{1}$, Jingliang Duan$^{5,*}$,
    Yao Lyu$^{1,*}$, Shengbo Eben Li$^{1,*}$}\\[0.6ex]
    $^{1}$\,College of Artificial Intelligence\,\&\,School of Vehicle and Mobility, Tsinghua University\\
    $^{2}$\,2030Lab, Yinwang Intelligent Technology Co., Ltd.\\
    $^{3}$\,Institute for Interdisciplinary Information Sciences, Tsinghua University\\
    $^{4}$\,Southeast University \quad
    $^{5}$\,University of Science and Technology Beijing\\[0.6ex]
    $^{\dagger}$\,Equal contribution. \quad
    $^{*}$\,Corresponding authors.%
  }%
}

\iclrfinalcopy

\begin{document}

\maketitle

\begin{abstract}
Autoregressive vision-language-action models (VLAs) rely on action tokenization to represent continuous trajectories as discrete sequences for prediction. A key challenge is that fine-grained action tokens preserve control precision but lead to long autoregressive sequences, while hierarchical tokenization can shorten decoding but does not inherently determine how trajectory information should be organized across scales. Existing tokenizers impose an ordering or multi-scale grouping on action tokens, but do not explicitly align each token group with the trajectory structure it is expected to represent. To address this challenge, we propose \textbf{TrajScale-VLA}, which uses trajectory supervision to guide the learning of an action token hierarchy, with early predictions capturing coarse motion and subsequent predictions recovering local detail. We first train a multi-scale residual tokenizer with a multi-scale trajectory refinement (MTR) objective that aligns cumulative reconstructions with targets at progressively finer temporal resolutions. This supervision assigns each scale a distinct reconstruction task within the action hierarchy. We then train a policy to predict the resulting token groups autoregressively across scales and in parallel within each scale, reducing the number of sequential decoding steps. TrajScale-VLA outperforms all compared StarVLA baselines, achieving success rates of 98.4\% on LIBERO and 59.8\% on RoboCasa-GR1. On real-world \emph{USB Pick-and-Insert}, which requires coordinated transport and fine alignment, it surpasses the best baseline in each setting by 13.3 and 26.7 percentage points under in-distribution and out-of-distribution conditions. These results highlight the importance of organizing action representations through trajectory supervision for autoregressive robot control.

\end{abstract}

\section{Introduction}
\label{sec:introduction}

Vision-language-action models (VLAs) provide a unified framework for multi-task robotic manipulation by mapping visual observations and language instructions to robot actions~\citep{brohan2023rt,kim2024openvla}. Their action generation mechanisms commonly follow two approaches, modeling actions in continuous space, as in $\pi_0$ and $\pi_{0.5}$~\citep{black2024pi_0,intelligence2025pi_}, or predicting discrete action token sequences~\citep{pertsch2025fast,wang2025vq,liu2025faster}. Autoregressive VLAs follow the latter approach by using an action tokenizer to encode continuous trajectories into discrete sequences and training the policy to predict these sequences conditioned on visual observations and language instructions. The predicted tokens are then decoded into continuous actions for robot execution. 

Tokenizer training determines how information about an entire action chunk is distributed across tokens and organized for prediction. While language tokens follow textual order, action tokens need not follow the temporal order of execution. Recent tokenizers organize action information from coarse motion structure to finer detail, using ordered tokens or multi-scale token groups to progressively refine the reconstructed trajectory. OAT learns ordered tokens that support decoding from prefixes, allowing additional tokens to refine action reconstructions~\citep{liu2026oat}. MINT uses frequency-domain reconstruction supervision to encourage coarse tokens to capture low-frequency motion structure and finer tokens to encode high-frequency details~\citep{huang2026mimic}.

\begin{wrapfigure}{r}{0.4\textwidth}
    \centering
    \includegraphics[
        width=\linewidth,
        trim={8.4cm 2cm 9.2cm 2.1cm}, % 裁剪顺序：左、下、右、上
        clip
    ]{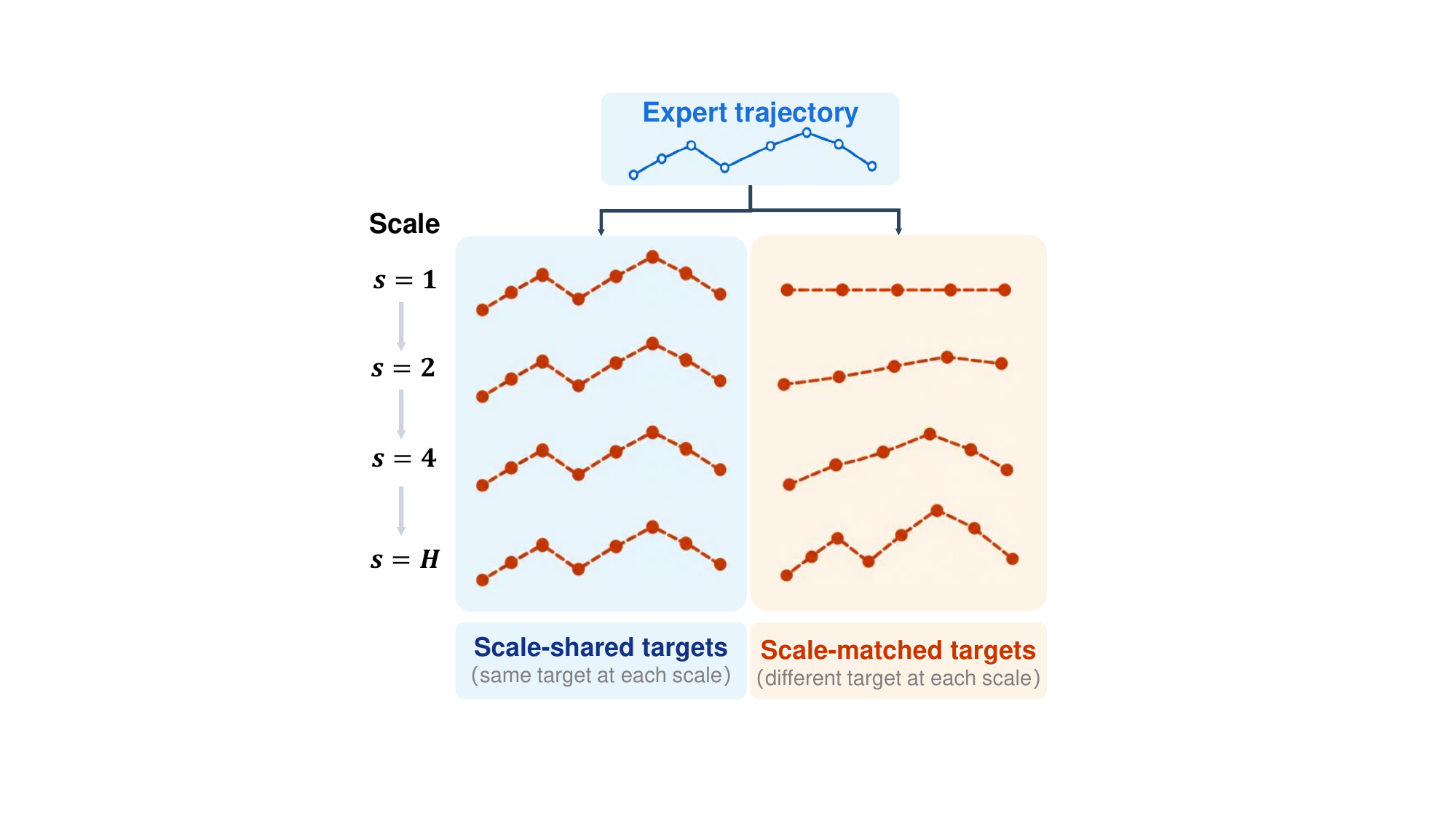}
    \vspace{-20pt}
    \caption{\textbf{Supervision targets across scales.}
    Shared full-trajectory targets versus scale-matched targets.}
    \label{fig:intro}
\end{wrapfigure}

These token hierarchies support progressive refinement, but the temporal structures that each intermediate reconstruction should recover remain implicit. When different token prefixes or scales share the complete trajectory as their reconstruction target, they are trained toward the same output without distinct temporal-resolution objectives. Figure~\ref{fig:intro} contrasts shared full-trajectory targets with our scale-matched targets, which explicitly assign coarse-to-fine trajectory objectives to successive scales. For policy learning, an effective hierarchy should also make coarse information predictable from observations and useful for conditioning later-scale predictions.

We propose \textbf{TrajScale-VLA}, which combines a trajectory-aligned action tokenizer with a scale-autoregressive policy. The tokenizer uses multi-scale residual quantization, with multi-scale trajectory refinement (MTR) supervising intermediate reconstructions against targets at corresponding temporal resolutions. To construct these targets, we average expert actions within temporal windows and linearly interpolate the pooled values to the original sequence length. Larger windows provide coarse motion summaries, whereas smaller windows retain more local variation. MTR compares the shared decoder's output from each intermediate cumulative latent representation with the corresponding target. After tokenizer training, the policy learns to autoregressively generate successive token groups conditioned on images, language instructions, and robot state, predicting all tokens within each scale in parallel. The frozen decoder converts the accumulated latent representation into continuous actions. Across LIBERO and RoboCasa-GR1, our model outperforms every baseline provided by StarVLA in task success rate. These results motivate closer examination of how intermediate supervision shapes the temporal structure of action representations and their use in robot control.
% On RoboCasa-GR1, policy prediction and prefix interventions further support more accurate coarse predictions, effective use of coarse information for refinement, and lower mean action error with policy-predicted tokens.

Our contributions are threefold:
\begin{itemize}
    \item We introduce multi-scale trajectory refinement (MTR), a trajectory-aligned supervision objective for hierarchical action tokenization. MTR supervises cumulative token representations against scale-matched trajectory targets, explicitly specifying the temporal structure each scale should encode and organizing action representations from coarse motion structure to finer trajectory details.

    \item We propose \textbf{TrajScale-VLA}, combining a trajectory-aligned tokenizer with a scale-autoregressive policy. Its MTR objective aligns shared-decoder reconstructions of cumulative latent representations with targets constructed through average pooling and linear interpolation.

    % \item TrajScale-VLA achieves higher task success rates than all baselines provided by StarVLA on both LIBERO and RoboCasa-GR1. Supervision ablations and intermediate reconstruction analyses further support the effectiveness of scale-matched trajectory supervision.
    \item TrajScale-VLA achieves higher task success rates than all baselines provided by StarVLA on both LIBERO and RoboCasa-GR1. Supervision ablations and \textcolor{revisionred}{policy prediction and prefix intervention analyses} further support the effectiveness of scale-matched trajectory supervision.
\end{itemize}

\section{Preliminaries}
\label{sec:preliminaries}

\paragraph{Autoregressive VLAs with VQ action tokenizers.}
Given visual observations, a language instruction, and robot state, collectively denoted by $c$, a VLA policy predicts an action chunk $A\in\mathbb{R}^{H\times d_a}$ with horizon $H$ and action dimension $d_a$. In a basic single-scale vector-quantized action tokenizer, an encoder $E$ produces $N$ latent vectors $F=E(A)=(f_1,\ldots,f_N)$~\citep{wang2025vq}. Each vector $f_i$ is matched to its nearest entry in a codebook of $V$ learned vectors, $\mathcal{C}=\{e_v\}_{v=1}^{V}$, yielding the discrete index $z_i=\arg\min_{1\leq v\leq V}\|f_i-e_v\|_2^2$. The selected codebook vectors form the quantized representation $\hat F=(e_{z_1},\ldots,e_{z_N})$, which a decoder $D$ reconstructs into actions as $\hat A=D(\hat F)$. The resulting indices constitute the token sequence $z=(z_1,\ldots,z_N)$, whose conditional distribution is modeled autoregressively,
\begin{equation}
    p_\theta(z\mid c)
    = \prod_{i=1}^{N}p_\theta(z_i\mid z_{<i},c),
    \label{eq:token_autoregression}
\end{equation}
where $\theta$ denotes policy parameters and $z_{<i}=(z_1,\ldots,z_{i-1})$ is the preceding token prefix. The policy is trained by minimizing token-level cross-entropy using ground-truth token prefixes. At inference, the policy autoregressively generates an action token sequence conditioned on $c$, and the corresponding codebook vectors are retrieved and passed to $D$ to produce continuous actions.

\paragraph{Multi-scale residual quantization.}
Multi-scale residual quantization extends the codebook matching and feature reconstruction steps between the encoder $E$ and decoder $D$ through residual accumulation across scales~\citep{tian2024visual}. We describe a simplified formulation for temporal features. Let $s_1<\cdots<s_K$ denote the temporal resolutions of $K$ scales, and let $\hat F_k\in\mathbb{R}^{N\times d_f}$ be the accumulated approximation of $F$ after scale $k$, initialized with $\hat F_0=0$. At each scale, the remaining residual $F-\hat F_{k-1}$ is downsampled to $s_k$ temporal positions while preserving the feature dimension $d_f$. Each of the resulting $s_k$ feature vectors is then quantized, yielding a token group $r_k$. Its codebook vectors are then upsampled and added to the accumulated representation,
\begin{equation}
\begin{aligned}
    r_k &= \mathcal{Q}_k\!\left(
        \operatorname{Down}_{s_k}(F-\hat F_{k-1})
    \right), \\
    \hat F_k &= \hat F_{k-1}
        + \operatorname{Up}\!\left(
            \operatorname{Lookup}_k(r_k)
        \right).
\end{aligned}
\label{eq:multiscale_residual_quantization}
\end{equation}
Here, $\mathcal{Q}_k$ assigns nearest-codeword indices at scale $k$, and $\operatorname{Lookup}_k$ retrieves the corresponding codebook vectors. $\operatorname{Down}_{s_k}$ reduces the temporal resolution to $s_k$, while $\operatorname{Up}$ restores it to that of $F$. The token groups $(r_1,\ldots,r_K)$ are serialized into $z$, and the final accumulated representation is decoded into actions as $\hat A=D(\hat F_K)$.

\section{Method}
\label{sec:method}
\begin{figure}[!t]
    \centering
    \includegraphics[width=\linewidth]{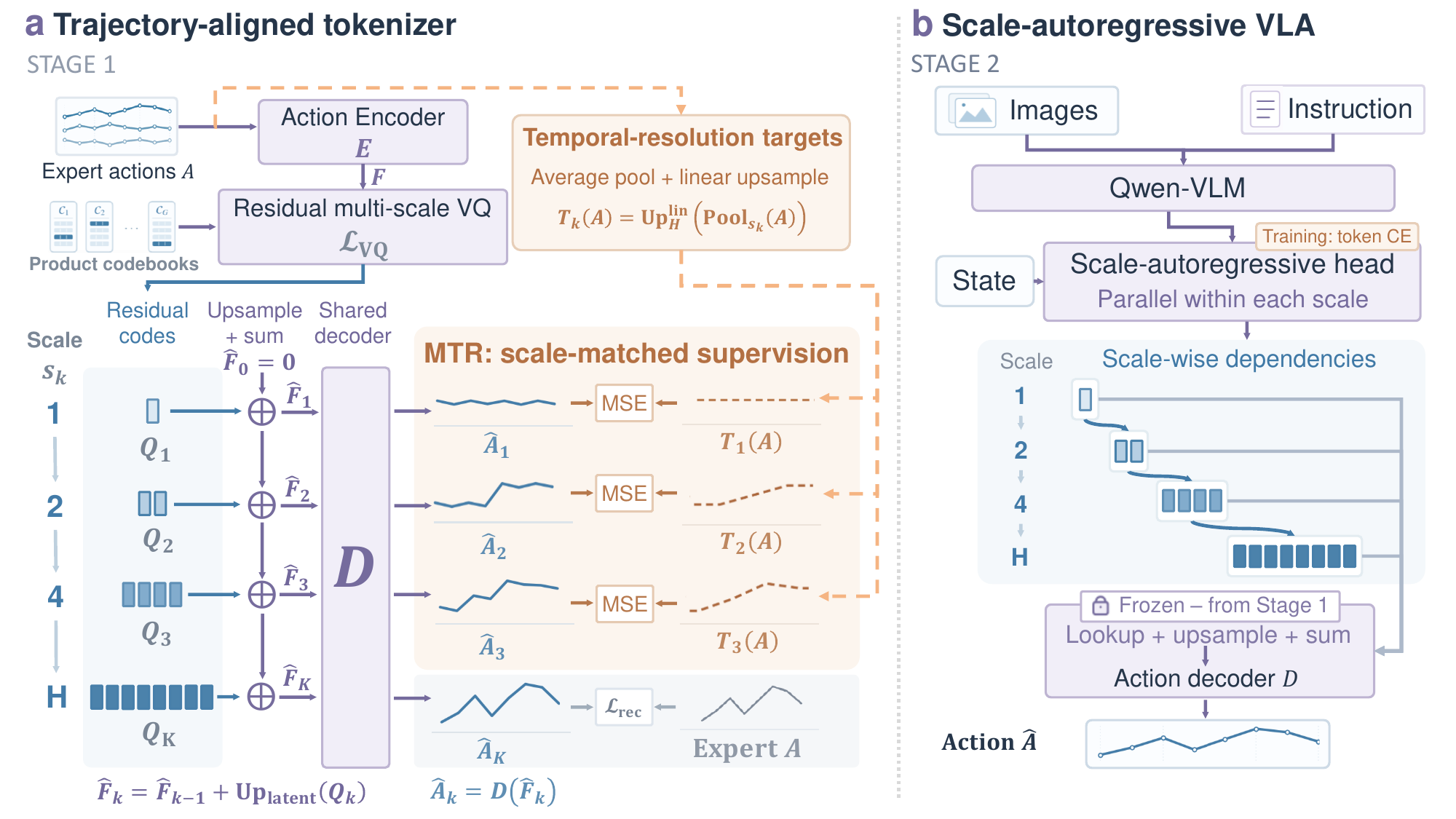}
    \caption{\textbf{Overview of TrajScale.} (a) A multi-scale residual tokenizer with a shared decoder. MTR aligns intermediate reconstructions with progressively finer temporal-resolution targets constructed by average pooling and linear interpolation. (b) Conditioned on images, instructions, and robot state, the VLA predicts tokens autoregressively across scales and in parallel within each scale. The accumulated latent representation is decoded into actions using the frozen Stage~1 decoder. Here, $T_k$ denotes the scale-matched target $T_{s_k}$ defined in Equation~\ref{eq:scale_matched_targets}.}
    \label{fig:framework}
\end{figure}

As shown in Figure~\ref{fig:framework}, TrajScale-VLA combines a trajectory-aligned action tokenizer with a scale-autoregressive policy. We first introduce the motivation and design of MTR, followed by two-stage training and coarse-to-fine inference.

\subsection{Multi-Scale Trajectory Refinement}
\label{sec:mtr}

Multi-scale residual quantization builds a hierarchy of latent representations, but leaves the temporal structure of intermediate action reconstructions implicit. This hierarchy alone does not ensure that early predictions establish a coarse trajectory for later scales to refine. We argue that supervision should explicitly guide this progression, with early reconstructions capturing coarse motion and later ones recovering finer temporal details. We therefore supervise intermediate reconstructions with trajectory targets at corresponding temporal resolutions.

Let $\hat A_k=D(\hat F_k)$ denote the full-length action reconstruction from the first $k$ scales, where $D$ is shared across scales. To construct its target, we average-pool the demonstrated action chunk $A$ to $s_k$ time steps and linearly interpolate the pooled sequence back to horizon $H$:
\begin{equation}
    T_{s_k}(A)
    =
    \operatorname{Up}^{\mathrm{lin}}_H
    \left(\operatorname{AvgPool}_{s_k}(A)\right).
    \label{eq:scale_matched_targets}
\end{equation}
Each chosen $s_k$ divides $H$, so each pooled value summarizes $H/s_k$ consecutive actions. Larger windows provide coarse motion summaries, while smaller windows retain more local variation. All targets have the same length $H$: at $s_k=1$, the target repeats the mean action over the chunk; at $s_k=H$, it recovers the complete action sequence, with $T_H(A)=A$.

\textcolor{revisionred}{This construction intentionally imposes a temporal prior on cumulative reconstructions.} Average pooling provides the best constant approximation within each window under squared error, making the window mean a representative summary of local actions. Linear interpolation then connects these summaries with gradual transitions. \textcolor{revisionred}{For fixed window means at their temporal centers, the piecewise linear interpolant with constant boundary extensions minimizes the integral of the squared first derivative.} The formal properties of this construction and their proof are provided in Appendix~\ref{app:target_properties}. \textcolor{revisionred}{ Alternative target constructions are compared in Appendix~\ref{app:target_construction}. }

Based on these targets, we define the multi-scale trajectory refinement (MTR) objective:
\begin{equation}
    \mathcal L_{\mathrm{mtr}}
    =
    \frac{1}{K-1}
    \sum_{k=1}^{K-1}
    \ell_w\!\left(\hat A_k,T_{s_k}(A)\right),
    \label{eq:mtr_loss}
\end{equation}
where $\ell_w$ denotes weighted mean squared error. Each term aligns the trajectory decoded from the first $k$ scales with its corresponding target. MTR supervises the non-final cumulative reconstructions, while the final reconstruction $\hat A_K$ is supervised directly against the complete action chunk $A$. 

\subsection{Two-Stage Training}
\label{sec:training}

\paragraph{Stage 1: Trajectory-Aligned Action Tokenization.}
Following Equation~\ref{eq:multiscale_residual_quantization}, we apply Product-VQ~\citep{jegou2010product} to the downsampled residual features at each scale. Each of the $s_k$ feature vectors is divided into $G$ channel groups of dimension $d_f/G$, with each group quantized using its own codebook of $V$ entries. The retrieved group embeddings are concatenated, upsampled, and added to the cumulative representation. The shared decoder reconstructs actions from these cumulative representations.

% \begin{equation}
% \begin{aligned}
% &\mathcal L_1 =
% \underbrace{
%     \|\hat A_K-A\|_{w^{\mathrm{rec}}}^{2}
% }_{\text{Final reconstruction}}
% +
% \underbrace{
%     \lambda_{\mathrm{vel}}
%     \|\Delta\hat A_K-\Delta A\|_{w^{\mathrm{vel}}}^{2}
% }_{\text{Temporal difference matching}}
% \\[4pt]
% &+
% \underbrace{
%     \lambda_{\mathrm{vq}}
%     \sum_{k=1}^{K}\sum_{g=1}^{G}
%     \frac{
%         \|\operatorname{sg}(u_{k,g})-q_{k,g}\|_F^2
%         +\beta\|u_{k,g}-\operatorname{sg}(q_{k,g})\|_F^2
%     }{n_{k,g}}
% }_{\text{Codebook and commitment}}
% +
% \underbrace{
%     \frac{\lambda_{\mathrm{mtr}}}{K-1}
%     \sum_{k=1}^{K-1}
%     \|\hat A_k-T_{s_k}(A)\|_{w_k^{\mathrm{mtr}}}^{2}
% }_{\text{MTR}}.
% \end{aligned}
% \label{eq:stage1_loss}
% \end{equation}

Alongside MTR, we supervise the final reconstruction against the complete demonstrated action sequence. A temporal-difference loss additionally matches the changes between consecutive actions, encouraging the reconstruction to follow the temporal variations in the demonstrations. For Product-VQ, the codebook loss updates the selected embeddings toward the residual features, while the commitment loss encourages these features to remain close to their assigned codewords. The complete Stage~1 objective is equation~\ref{eq:stage1_loss},

\begin{equation}
\begin{aligned}
&\mathcal L_1 =
\underbrace{
    \|\hat A_K-A\|_{w^{\mathrm{rec}}}^{2}
}_{\text{Final reconstruction}}
+
\underbrace{
    \lambda_{\mathrm{vel}}
    \|\Delta\hat A_K-\Delta A\|_{w^{\mathrm{vel}}}^{2}
}_{\text{Temporal difference matching}}
\\[4pt]
&+
\underbrace{
    \lambda_{\mathrm{vq}}
    \sum_{k=1}^{K}\sum_{g=1}^{G}
    \frac{
        \|\operatorname{sg}(u_{k,g})-q_{k,g}\|_F^2
        +\beta\|u_{k,g}-\operatorname{sg}(q_{k,g})\|_F^2
    }{n_{k,g}}
}_{\text{Codebook and commitment}}
+
\underbrace{
    \frac{\lambda_{\mathrm{mtr}}}{K-1}
    \sum_{k=1}^{K-1}
    \|\hat A_k-T_{s_k}(A)\|_{w_k^{\mathrm{mtr}}}^{2}
}_{\text{MTR}}.
\end{aligned}
\label{eq:stage1_loss}
\end{equation}

Here, $\Delta X_t=X_{t+1}-X_t$ denotes the first temporal difference, and $\|X\|_w^2=\sum_i w_iX_i^2/\sum_i w_i$ denotes weighted squared error, where $i$ indexes scalar entries and $w$ includes loss-specific weights and action-dimension masks. For quantization, $u_{k,g}$ and $q_{k,g}$ are the downsampled residual features and their selected codebook embeddings for group $g$ at scale $k$, with $n_{k,g}$ denoting their number of scalar entries; $\operatorname{sg}$ stops gradients, and $\beta$ weights the commitment term. The coefficients $\lambda_{\mathrm{vel}}$, $\lambda_{\mathrm{vq}}$, and $\lambda_{\mathrm{mtr}}$ weight temporal-difference matching, quantization, and MTR, respectively. This objective jointly updates the encoder, codebooks, and decoder. 

\paragraph{Stage 2: Scale-Autoregressive Policy Learning.} After Stage~1, we freeze the action tokenizer and use its encoder $E$ to map each demonstrated action chunk $A$ to latent features $F=E(A)$. Multi-scale residual Product-VQ then converts $F$ into $K$ token groups $(r_1,\ldots,r_K)$ at resolutions $s_1,\ldots,s_K$. At scale $k$, each of the $s_k$ downsampled residual vectors is split into $G$ channel groups, each assigned the index of its nearest codebook entry. Thus, $r_k\in\{1,\ldots,V\}^{s_k\times G}$ contains $s_kG$ discrete tokens. We serialize these groups from coarse to fine into a sequence $z$ of length $N_{\mathrm{tok}}=G\sum_{k=1}^{K}s_k$ and store it in a token cache. During Stage~2 training, each cached sequence is paired with its corresponding conditioning input $c$ and serves as the policy's prediction target.

The policy learns to predict these token groups from coarse to fine, conditioning each scale on $c$ and the preceding groups $r_{<k}=(r_1,\ldots,r_{k-1})$. Within each scale, all temporal positions and Product-VQ groups are predicted in parallel. The resulting distribution factorizes as,
\begin{equation}
    p_\theta(z\mid c)
    =
    \prod_{k=1}^{K}
    \prod_{t=1}^{s_k}
    \prod_{g=1}^{G}
    p_\theta\!\left(r_{k,t,g}\mid r_{<k},c\right),
    \label{eq:scale_autoregression}
\end{equation}
where $r_{k,t,g}$ denotes the token at temporal position $t$ and channel group $g$ of scale $k$. The first scale is predicted from $c$ alone. During training, predictions at scale $k$ are conditioned on the ground-truth token groups $r_{<k}$ retrieved from the token cache.

We train the policy by minimizing label-smoothed cross-entropy averaged over all tokens in each action chunk,
\begin{equation}
    \mathcal L_2
    =
    -\frac{1}{N_{\mathrm{tok}}}
    \sum_{k=1}^{K}
    \sum_{t=1}^{s_k}
    \sum_{g=1}^{G}
    \sum_{v=1}^{V}
    \tilde y_{k,t,g,v}
    \log p_\theta\!\left(r_{k,t,g}=v\mid r_{<k},c\right),
    \label{eq:stage2_loss}
\end{equation}
where $\tilde y_{k,t,g,v}=(1-\varepsilon)\mathbb{I}[v=r_{k,t,g}]+\varepsilon/V$ is the smoothed target probability for codebook index $v$, $\mathbb{I}$ denotes the indicator function, and $\varepsilon=0.02$. Normalization by $N_{\mathrm{tok}}$ gives equal weight to each token across scales and Product-VQ groups. This objective updates only the policy parameters $\theta$, while the action tokenizer remains frozen.

\subsection{Coarse-to-Fine Action Generation}
\label{sec:inference}

At inference, the trained policy generates token groups using its own predictions as context. We encode the conditioning input $c$ once and reuse it throughout generation. \textcolor{revisionred}{Earlier-scale token embeddings condition a separate action head, without being fed back through the VLM.} At scale $k$, the policy conditions on $c$ and the previously generated groups $\hat r_{<k}=(\hat r_1,\ldots,\hat r_{k-1})$, selecting the most probable codebook index for each token,
\begin{equation}
    \hat r_{k,t,g}
    =
    \arg\max_{v\in\{1,\ldots,V\}}
    p_\theta\!\left(r_{k,t,g}=v\mid\hat r_{<k},c\right).
    \label{eq:scale_generation}
\end{equation}
The first scale uses only $c$. All $s_kG$ tokens within each scale are predicted in parallel, and the resulting group provides additional context for subsequent scales. Generating the complete token sequence therefore requires $K$ sequential prediction rounds. \textcolor{revisionred}{
With $G=16$, the LIBERO and RoboCasa-GR1 configurations generate 240 and 496 tokens in 4 and 5 sequential action-head rounds.}

Once all scales have been generated, we reconstruct the action chunk using the frozen codebooks and shared decoder. At each scale, codebook lookup retrieves and concatenates the $G$ group embeddings along the channel dimension. These features are upsampled to the common latent resolution and summed,
\begin{equation}
    \hat F_K
    =
    \sum_{k=1}^{K}
    \operatorname{Up}\!\left(
        \operatorname{Lookup}_k(\hat r_k)
    \right),
    \qquad
    \hat A=D(\hat F_K).
    \label{eq:action_generation}
\end{equation}
The decoder is applied once to the final accumulated representation, producing the complete action chunk $\hat A\in\mathbb{R}^{H\times d_a}$.

\begin{algorithm}[t]
\caption{TrajScale-VLA Training and Inference}
\label{alg:trajscale}
\small
\begin{algorithmic}[1]
\Require Demonstrations $\mathcal D=\{(c,A)\}$; encoder $E$,
Product-VQ codebooks, decoder $D$; policy $p_\theta$;
scales $\{s_k\}_{k=1}^{K}$.

\Statex \textbf{I. Training}
\For{each Stage~1 training step}
    \State Sample action chunks $A$ from $\mathcal D$;
    encode $F\gets E(A)$.
    \State Obtain cumulative features $\{\hat F_k\}_{k=1}^{K}$
    by residual Product-VQ using Eq.~\ref{eq:multiscale_residual_quantization}.
    \State Decode $\hat A_k\gets D(\hat F_k)$
    for $k=1,\ldots,K$.
    \State Construct targets $T_{s_k}(A)$ for $k<K$
    using Eq.~\ref{eq:scale_matched_targets}.
    \State Update $E$, the codebooks, and $D$
    by minimizing $\mathcal L_1$ in Eq.~\ref{eq:stage1_loss}.
\EndFor
\State Freeze the tokenizer and cache token labels $z$
for each demonstration.
\For{each Stage~2 training step}
    \State Sample paired conditioning inputs $c$
    and cached token labels $z$.
    \State Predict token groups conditioned on ground-truth
    $r_{<k}$ using Eq.~\ref{eq:scale_autoregression}.
    \State Update $\theta$ by minimizing $\mathcal L_2$
    in Eq.~\ref{eq:stage2_loss}.
\EndFor

\Statex \textbf{II. Inference}
\State Encode current input $c$ once;
initialize an empty generated token prefix.
\For{$k=1,\ldots,K$}
    \State Predict all $s_kG$ tokens in $\hat r_k$
    in parallel using Eq.~\ref{eq:scale_generation}.
    \State Append $\hat r_k$ to the generated prefix.
\EndFor
\State Accumulate the retrieved features and decode $\hat A$
using Eq.~\ref{eq:action_generation}.
\State \Return $\hat A$.
\end{algorithmic}
\end{algorithm}

\section{Experiments}
\label{sec:experiments}
We evaluate TrajScale-VLA on LIBERO and RoboCasa-GR1, followed by real-world USB grasping and insertion experiments with an xArm robot. We examine the contribution of scale-matched supervision through ablations and trajectory representation analysis.

\subsection{Simulation Experiments}
\label{sec:simulation_experiments}

\paragraph{Experimental Setup and Evaluation Protocol.} We evaluate TrajScale-VLA on LIBERO~\citep{liu2023libero} and RoboCasa-GR1~\citep{nasiriany2024robocasa, bjorck2025gr00t} using the StarVLA evaluation infrastructure~\citep{community2026starvla}. Our LIBERO evaluation covers the Spatial, Object, Goal, and Long suites, each containing 10 tasks with 50 demonstrations per task. These suites cover spatial relations, object variation, task goals, and long-horizon manipulation. RoboCasa-GR1 contains 24 tabletop manipulation tasks for the GR1 humanoid robot, with 1,000 demonstrations per task~\citep{ye2026starvla}. We report success rates for each LIBERO suite and their overall average, and the mean success rate across all 24 RoboCasa-GR1 tasks. We compare against representative autoregressive and continuous-action VLA baselines, with their robot-data pretraining settings indicated in Tables~\ref{tab:libero} and~\ref{tab:robocasa}. Further details on the experimental setup are provided in Appendix~\ref{app:experimental_setup}.

\paragraph{Base Model and Implementation.} We implement TrajScale-VLA within StarVLA~\citep{community2026starvla} using a Qwen3-VL-4B~\citep{bai2025qwen3} backbone. We use action horizons of 8 and 16, with scales $\{1,2,4,8\}$ and $\{1,2,4,8,16\}$, for LIBERO and RoboCasa-GR1, respectively. The tokenizer uses 16 product codebooks, each containing 512 entries. In Stage~1, we initialize the encoder and decoder through autoencoder training before training the residual quantization model with MTR. In Stage~2, we freeze the tokenizer and fine-tune the VLM and scale-autoregressive prediction head. We use AdamW with a VLM learning rate of $10^{-5}$; the remaining trainable modules use $2\times10^{-5}$ on LIBERO and $10^{-4}$ on RoboCasa-GR1. Further details on the base model (Qwen3-VL-4B) and training hyperparameters are provided in Appendix~\ref{app:base_model_hyperparameters}.

\begin{table}[t]
  \centering
  \caption{\textbf{Success rates on LIBERO (\%).} Best results are bold with green shading; second-best results use pale green, including ties. Robo. P.T. denotes prior robot-data policy pretraining, excluding generic VLM and standalone tokenizer pretraining.}
  \label{tab:libero}

  \small
  \setlength{\tabcolsep}{4pt}
  \renewcommand{\arraystretch}{1.12}

  \begin{tabularx}{\linewidth}{lcYYYYY}
    \toprule
    Method & Robo. P.T.
      & Spatial & Object & Goal & Long & Avg. $\uparrow$ \\
    \midrule

    OpenVLA-OFT~\citep{kim2025fine} & \tsyes
      & 97.6 & 98.4 & 97.9 & 94.5 & 97.1 \\

    $\pi_0$~\citep{black2024pi_0} & \tsyes
      & 96.8 & 98.8 & 95.8 & 85.2 & 94.2 \\

    $\pi_0$ + FAST~\citep{pertsch2025fast} & \tsyes
      & 96.4 & 96.8 & 88.6 & 60.2 & 85.5 \\

    $\pi_{0.5}$~\citep{intelligence2025pi_} & \tsyes
      & \tssecond{98.8} & 98.2 & 98.0 & 92.4 & 96.9 \\

    GR00T-N1.6~\citep{bjorck2025gr00t} & \tsyes
      & 97.5 & 98.5 & 97.5 & 94.4 & 97.0 \\

    VLA-JEPA~\citep{sun2026vla} & \tsyes
      & 96.2 & \tssecond{99.6} & 97.2 & \tssecond{95.8} & 97.2 \\

    \midrule

    StarVLA-FAST~\citep{community2026starvla} & \tsno
      & 97.3 & 97.4 & 96.3 & 90.6 & 95.4 \\

    StarVLA-OFT~\citep{community2026starvla} & \tsno
      & 97.8 & 98.6 & 96.2 & 93.8 & 96.6 \\

    StarVLA-$\pi$~\citep{community2026starvla} & \tsno
      & \tssecond{98.8} & \tssecond{99.6} & 95.8 & 88.4 & 95.7 \\

    StarVLA-GR00T~\citep{community2026starvla} & \tsno
      & 97.8 & 98.8 & 97.4 & 92.0 & 96.5 \\

    StarVLA-$\alpha$~\citep{ye2026starvla} & \tsno
      & \tsbest{99.0}
      & \tsbest{99.8}
      & \tssecond{98.5}
      & 94.1
      & \tssecond{97.9} \\

    \midrule

    \textbf{TrajScale-VLA (Ours)} & \tsno
      & \tsbest{99.0}
      & \tsbest{99.8}
      & \tsbest{98.8}
      & \tsbest{96.0}
      & \tsbest{98.4} \\

    \bottomrule
  \end{tabularx}

  \par\vspace{4pt}
\end{table}

\begin{table}[t]
  \centering
  \caption{\textbf{Average success on RoboCasa-GR1 (\%).}
  Pretraining and highlighting follow Table~\ref{tab:libero}.
  StarVLA averages are as reported.}
  \label{tab:robocasa}

  \small
  \setlength{\tabcolsep}{6pt}
  \renewcommand{\arraystretch}{1.10}

  \begin{tabular}{lcc}
    \toprule
    Method & Robo. P.T. & Avg. $\uparrow$ \\
    \midrule

    GR00T-N1.6~\citep{bjorck2025gr00t}
      & \tsyes & 47.6 \\

    LangForce~\citep{lian2026langforce}
      & \tsno & 52.6 \\

    VP-VLA~\citep{wang2026vp}
      & \tsno & 53.8 \\

    DualCoT-VLA~\citep{zhong2026dualcot}
      & \tsno & 55.1 \\

    $\pi_{0.5}$~\citep{intelligence2025pi_}
      & \tsyes & 37.0 \\

    FoMoVLA~\citep{li2026fomovla}
      & \tsno & 56.9 \\

    Qwen-VLA-Instruct~\citep{wang2026qwen}
      & \tsyes & 56.7 \\

    ABot-M0~\citep{yang2026abot}
      & \tsyes & \tssecond{58.3} \\

    \midrule

    StarVLA-FAST~\citep{community2026starvla}
      & \tsno & 39.0 \\

    StarVLA-OFT~\citep{community2026starvla}
      & \tsno & 48.8 \\

    StarVLA-$\pi$~\citep{community2026starvla}
      & \tsno & 43.9 \\

    StarVLA-GR00T~\citep{community2026starvla}
      & \tsno & 47.8 \\

    StarVLA-$\alpha$~\citep{ye2026starvla}
      & \tsno & 53.8 \\

    \midrule

    \textbf{TrajScale-VLA (Ours)}
      & \tsno & \tsbest{59.8} \\

    \bottomrule
  \end{tabular}
\end{table}

\paragraph{Main Results.} Tables~\ref{tab:libero} and~\ref{tab:robocasa} summarize the simulation results. The sources of the baseline success rates in Tables~\ref{tab:libero} and~\ref{tab:robocasa} are detailed in Appendix~\ref{app:baseline_results_sources}. TrajScale-VLA achieves the highest average success rates among the compared methods on both benchmarks without prior robot-data policy pretraining. On LIBERO, it reaches 98.4\%, exceeding StarVLA-$\alpha$ by 0.5 percentage points. It matches the strongest baseline on Spatial and Object and achieves the highest success rates on Goal and Long, demonstrating consistent performance across all four suites. On RoboCasa-GR1, TrajScale-VLA achieves 59.8\%, surpassing ABot-M0 by 1.5 percentage points and StarVLA-$\alpha$ by 6.0 percentage points. Compared with the autoregressive StarVLA-FAST baseline, the improvements are 3.0 and 20.8 percentage points on LIBERO and RoboCasa-GR1, respectively. Together, these results support the effectiveness of trajectory-aligned tokenization and scale-autoregressive generation across both manipulation benchmarks.

\paragraph{Effect of Intermediate Supervision.} Table~\ref{tab:supervision} compares intermediate supervision strategies within the same tokenizer backbone. MTR improves success over w/o MTR by 2.2 and 9.0 percentage points on LIBERO and RoboCasa-GR1, respectively, over OAT-style supervision by 1.4 and 8.2 points, and over MINT-style supervision by 1.2 and 6.5 points. MTR also achieves the lowest final reconstruction MSE on both benchmarks. On RoboCasa-GR1, its 9.0-point success gain over w/o MTR accompanies only a 1.35\% reduction in final MSE, suggesting that reconstruction accuracy alone does not fully characterize downstream policy performance. Lower intermediate MSE against common scale-matched targets provides a diagnostic of better temporal-resolution alignment. Cumulative token-prefix reconstructions further show that MTR follows progressively refined targets, while OAT- and MINT-style variants approximate the complete trajectory at early scales (Figure~\ref{fig:prefix_reconstruction}). The spectra of successive reconstruction increments reveal a clearer progression from low- to high-frequency corrections under MTR, consistent with coarse-to-fine organization (Figure~\ref{fig:correction_spectrum}). Diagnostic details are provided in Appendix~\ref{app:scale_diagnostics}.

\begin{table}[!ht]
  \centering
  \caption{\textbf{Ablation of intermediate supervision.}
  All variants except StarVLA-FAST share the tokenizer backbone.
  OAT- and MINT-style variants use full-trajectory and
  full DCT-spectrum targets, respectively.
  Inter. MSE denotes intermediate trajectory MSE
  against common scale-matched targets.}
  \label{tab:supervision}

  \small
  \setlength{\tabcolsep}{3pt}
  \renewcommand{\arraystretch}{1.15}

  \begin{adjustbox}{max width=\linewidth}
    \begin{tabular}{lcccccc}
      \toprule

      \multirow{3}{*}{Method}
        & \multicolumn{4}{c}{Stage 1}
        & \multicolumn{2}{c}{Stage 2} \\

      \cmidrule(lr){2-5}
      \cmidrule(l){6-7}

        & \multicolumn{2}{c}{Final MSE $\downarrow$}
        & \multicolumn{2}{c}{Inter. MSE $\downarrow$}
        & \multicolumn{2}{c}{Success (\%) $\uparrow$} \\

      \cmidrule(lr){2-3}
      \cmidrule(lr){4-5}
      \cmidrule(l){6-7}

        & LIBERO & RoboCasa-GR1
        & LIBERO & RoboCasa-GR1
        & LIBERO & RoboCasa-GR1 \\

      \midrule

      StarVLA-FAST~\citep{community2026starvla}
        & \tsnum{4.056}{-4}
        & \tsnum{2.155}{-4}
        & ---
        & ---
        & 95.4
        & 39.0 \\

      \midrule

      w/o MTR
        & \tsnum{6.165}{-5}
        & \tssecondnum{3.632}{-6}
        & \tsnum{3.446}{-2}
        & \tssecondnum{6.754}{-3}
        & 96.2
        & 50.8 \\

      OAT-style~\citep{liu2026oat}
        & \tssecondnum{5.969}{-5}
        & \tsnum{5.178}{-6}
        & \tsnum{1.140}{-3}
        & \tsnum{1.001}{-2}
        & 97.0
        & 51.6 \\

      MINT-style~\citep{huang2026mimic}
        & \tsnum{5.997}{-5}
        & \tsnum{5.127}{-6}
        & \tssecondnum{1.029}{-3}
        & \tsnum{1.000}{-2}
        & \tssecond{97.2}
        & \tssecond{53.3} \\

      \midrule

      \textbf{TrajScale-VLA (Ours)}
        & \tsbestnum{5.731}{-5}
        & \tsbestnum{3.583}{-6}
        & \tsbestnum{8.104}{-4}
        & \tsbestnum{6.777}{-5}
        & \tsbest{98.4}
        & \tsbest{59.8} \\

      \bottomrule
    \end{tabular}
  \end{adjustbox}
\end{table}

\paragraph{\textcolor{revisionred}{Inference Efficiency.}}
\begin{wraptable}{r}{0.58\textwidth}
  \centering
  \caption{\textcolor{revisionred}{
    Per-chunk inference latency on LIBERO and RoboCasa-GR1
    (ms; lower is better).
  }}
  \label{tab:inference_efficiency}
  {\color{revisionred}
    \small
    \setlength{\tabcolsep}{3pt}
    \begin{tabularx}{\linewidth}{@{}Xrr@{}}
      \toprule
      Method & LIBERO & RoboCasa-GR1 \\
      \midrule
      TrajScale-VLA & 73.61 & 78.58 \\
      Flat AR & 257.78 & 414.08 \\
      StarVLA-$\pi$ (4 steps) & 214.92 & 218.94 \\
      StarVLA-GR00T (4 steps) & 80.47 & 80.03 \\
      StarVLA-GR00T (10 steps) & 136.14 & 133.19 \\
      StarVLA-OFT & 49.06 & 48.14 \\
      StarVLA-FAST & 347.77 & 918.25 \\
      \bottomrule
    \end{tabularx}
  }
\end{wraptable}

\textcolor{revisionred}{
Following the per-chunk latency reporting of FAST~\citep{pertsch2025fast},
we benchmark inference at batch size 1 on an NVIDIA H100.
Timing includes input preprocessing, VLM inference, action generation,
and output postprocessing, excluding network communication and robot
execution. Table~\ref{tab:inference_efficiency} reports latency in
milliseconds per action chunk on both benchmarks.
}

\textcolor{revisionred}{
Across the two benchmarks, TrajScale-VLA achieves
$3.50$--$5.27\times$, $4.72$--$11.69\times$, and
$2.79$--$2.92\times$ speedups over Flat AR, StarVLA-FAST,
and StarVLA-$\pi$, respectively.
Its latency is comparable to 4-step GR00T and lower than 10-step GR00T,
while OFT remains faster with its MLP action head.
Parallel prediction within each scale~\citep{tian2024visual}
reduces sequential action generation to 4 and 5 action-head rounds
on LIBERO and RoboCasa-GR1, respectively.
}

\subsection{Real-World Evaluation}
\label{sec:real_world}

\begin{wrapfigure}{r}{0.50\textwidth}
    \centering
    \includegraphics[
        width=\linewidth,
        trim={0cm 0cm 0cm 0cm}, % 左、下、右、上
        clip
    ]{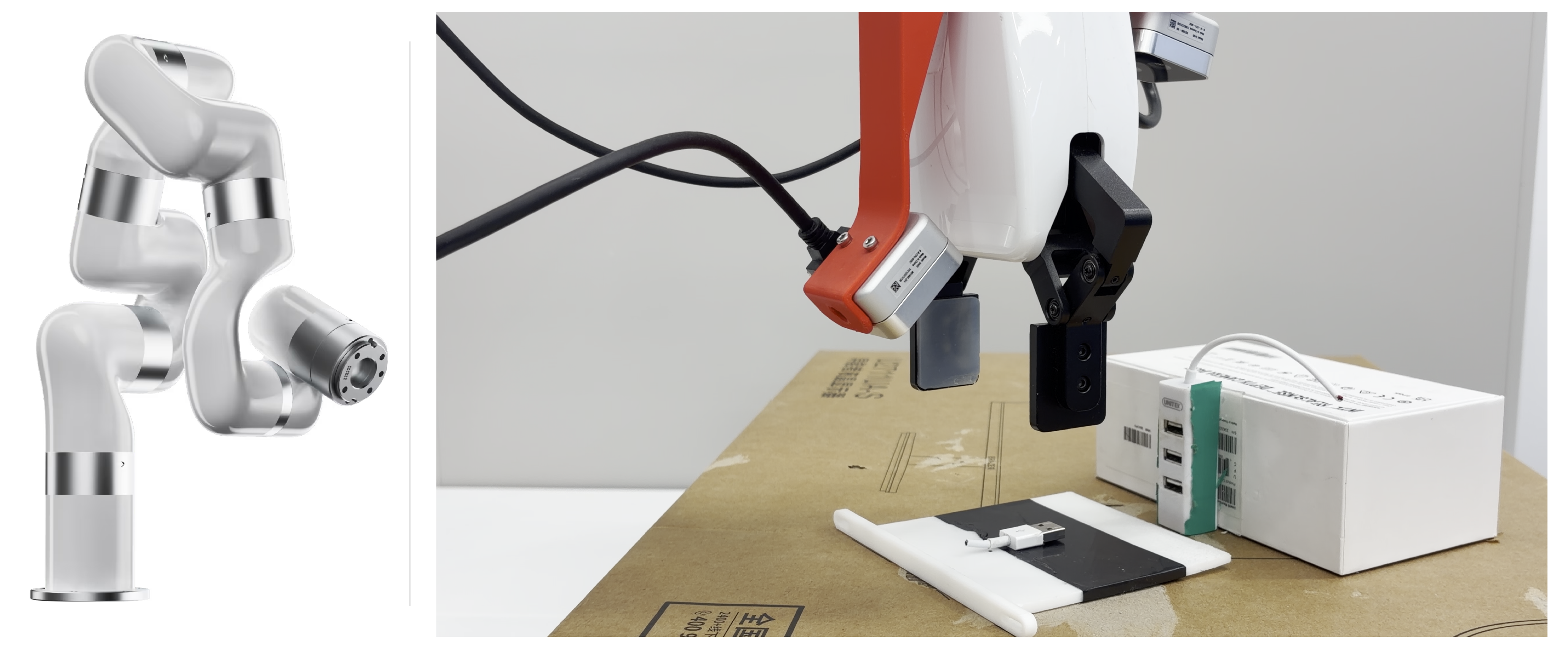}
    \par\vspace{-1pt}
    \caption{\textbf{Real-world setup.}
    The xArm platform for USB grasping and insertion.}
    \label{fig:xarm_setup}
\end{wrapfigure}

\paragraph{Robot Platform and Tasks.}
We use an xArm manipulator equipped with a gripper, as shown in Figure~\ref{fig:xarm_setup}. Two wrist-mounted cameras observe the tabletop and the target USB port, respectively. In the \emph{USB Pick-and-Insert} task, the robot must grasp a USB connector from the tabletop and insert it into the port. This precision manipulation task is challenging because small positional or angular errors can prevent successful insertion, requiring coordinated reaching and grasping followed by accurate local alignment. It provides a practical setting to examine whether MTR's supervision across temporal resolutions helps the policy capture overall motion structure while preserving the fine action variations needed for insertion. Further details on the robot platform and tasks are provided in Appendix~\ref{sec:hardware_task}.

\paragraph{Data Collection and Training.} We collect 720 demonstrations of \emph{USB Pick-and-Insert} through VR teleoperation, comprising 116,298 recorded time steps and totaling 3.23 hours of demonstration data. Each demonstration includes RGB observations from both wrist-mounted cameras, robot states, and seven-dimensional actions consisting of end-effector translation and rotation increments and a gripper command. We use all demonstrations for training, following the two-stage procedure in Section~\ref{sec:training}. First, we train the action tokenizer on demonstrated action chunks with the Stage~1 objective. We then freeze the tokenizer, precompute the multi-scale token labels, and train the policy to predict these labels from the corresponding conditioning inputs. Detailed data collection and training configurations are provided in Appendix~\ref{app:real_data_training}.

\begin{wrapfigure}{r}{0.50\textwidth}
    \centering
    \includegraphics[width=\linewidth]{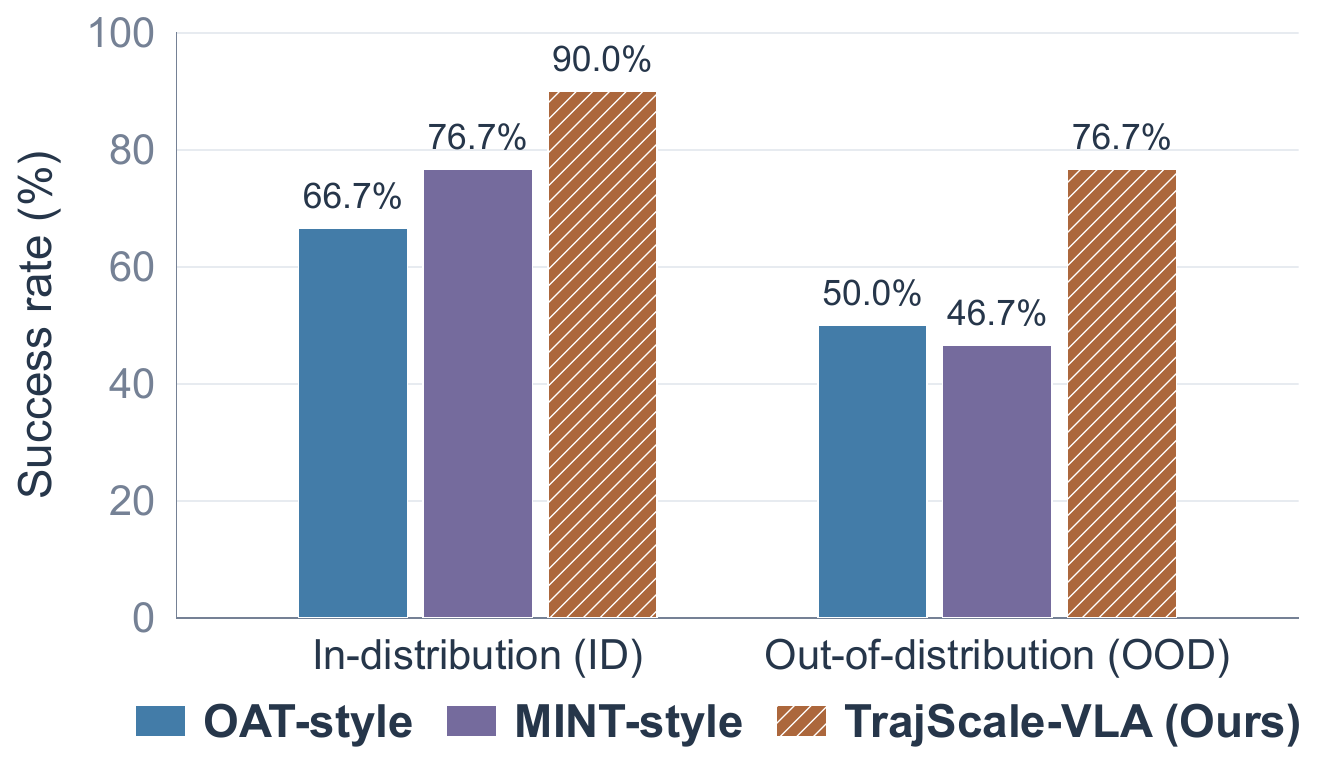}
    \par\vspace{-1pt}
    \caption{\textbf{Real-world evaluation.}
    Success rates under ID and OOD settings.}
    \label{fig:real_world_success}
\end{wrapfigure}

\paragraph{Evaluation and Results.} We compare TrajScale-VLA with OAT-style and MINT-style supervision using the same tokenizer and policy backbones. Each method is evaluated over 30 trials under each of two conditions. In-distribution (ID) trials use initial configurations within the demonstration distribution, whereas out-of-distribution (OOD) trials introduce unseen positions for both the USB connector and the socket. Detailed evaluation settings and success criteria are provided in Appendix~\ref{app:real_world_evaluation}. All methods are tested on the same initial layouts. A trial is successful if the robot grasps the connector and fully inserts it into the socket without human intervention. Figure~\ref{fig:real_world_success} summarizes the comparison. OAT-style achieves success rates of 66.7\% and 50.0\% under ID and OOD conditions, respectively, while MINT-style achieves 76.7\% and 46.7\%. The corresponding success rates for TrajScale-VLA are 90.0\% and 76.7\%. Representative rollout analyses are provided in Appendix~\ref{app:real_world_rollouts}.

\section{Related Work}
\label{sec:related_work}

\paragraph{Action Generation in VLA Models.} VLA models commonly generate actions in continuous space or predict discrete action tokens. Continuous approaches include flow matching in $\pi_0$~\citep{black2024pi_0} and the action expert of $\pi_{0.5}$~\citep{intelligence2025pi_}, and direct regression in OpenVLA-OFT~\citep{kim2025fine}. For discrete prediction, the central design choice is how to tokenize continuous actions. Early methods use scalar discretization, with RT-2~\citep{brohan2023rt} and OpenVLA~\citep{kim2024openvla} assigning each action dimension to a discrete bin. To exploit temporal redundancy beyond individual action values, FAST~\citep{pertsch2025fast} introduces analytical compression through the discrete cosine transform, coefficient quantization, and byte-pair encoding. Moving from predefined signal transformations to learned latent representations, neural tokenizers train encoders and codebooks for action reconstruction. VQ-BeT~\citep{lee2024behavior} uses residual vector quantization, while VQ-VLA~\citep{wang2025vq} integrates a convolutional residual VQ-VAE trained on real and simulated trajectories into VLA policies. Beyond learning codebooks, a further question is which token structures are best suited to action prediction in VLA models.

\paragraph{Structured Action Tokenization.} To design token structures suited to VLA prediction, FASTer~\citep{liu2025faster} organizes action chunks along temporal and action dimensions and adopts block-wise autoregressive decoding. ActionCodec~\citep{dong2026actioncodec} further examines how token stability, semantic alignment, and dependencies affect VLA learning. A related direction explores coarse-to-fine token representations, implementing this hierarchy through ordered prefixes or token groups at different temporal resolutions. OAT~\citep{liu2026oat} randomly retains prefixes of different lengths and trains them to reconstruct complete action chunks. MINT~\citep{huang2026mimic} adopts multi-scale residual quantization and supervises cumulative reconstructions in the frequency domain. Both methods provide intermediate supervision, but use the complete trajectory as the reference in the time and frequency domains, respectively. TrajScale-VLA extends this direction by assigning different temporal-resolution targets to different scales. Constructed through average pooling and linear interpolation, these targets explicitly specify the trajectory structure each cumulative representation should recover.

\section{Conclusion}
\label{sec:conclusion}
We presented TrajScale-VLA, which learns a trajectory-aligned action token hierarchy for coarse-to-fine generation. Its MTR objective assigns intermediate reconstructions targets at progressively finer temporal resolutions, giving each scale an explicit reconstruction task. The policy follows this hierarchy through autoregressive prediction across scales and parallel prediction within each scale. Experiments on LIBERO and RoboCasa-GR1, together with supervision ablations, support the effectiveness of scale-matched targets for downstream control. These findings highlight the importance of specifying what intermediate representations should recover when designing action tokenizers for autoregressive policies.

\textbf{Limitations and Future Work.} Our tokenizer is trained independently of the policy and remains frozen during policy learning, so its reconstruction objectives do not directly account for token prediction errors at inference. Future work could explore joint optimization or training with policy-generated tokens to better align representation learning with downstream prediction and improve robustness to token errors.

\clearpage

\subsection*{AI use statement}

We used generative AI tools solely for language polishing and improving the clarity of the manuscript. These tools were not used for research ideation, method development, code generation, experiments, or data analysis. We reviewed all AI-assisted edits and take full responsibility for the final content of this work, including its text, claims, and results.

\bibliography{iclr2027_conference}

@article{kim2025fine,
  title={Fine-tuning vision-language-action models: Optimizing speed and success},
  author={Kim, Moo Jin and Finn, Chelsea and Liang, Percy},
  journal={arXiv preprint arXiv:2502.19645},
  year={2025}
}

@article{black2024pi_0,
  title={{$\pi_0$}: A Vision-Language-Action Flow Model for General Robot Control},
  author={Black, Kevin and Brown, Noah and Driess, Danny and Esmail, Adnan and Equi, Michael and Finn, Chelsea and Fusai, Niccolo and Groom, Lachy and Hausman, Karol and Ichter, Brian and others},
  journal={arXiv preprint arXiv:2410.24164},
  year={2024}
}

@article{pertsch2025fast,
  title={Fast: Efficient action tokenization for vision-language-action models},
  author={Pertsch, Karl and Stachowicz, Kyle and Ichter, Brian and Driess, Danny and Nair, Suraj and Vuong, Quan and Mees, Oier and Finn, Chelsea and Levine, Sergey},
  journal={arXiv preprint arXiv:2501.09747},
  year={2025}
}

@article{intelligence2025pi_,
  title={{$\pi_{0.5}$}: a Vision-Language-Action Model with Open-World Generalization},
  author={Intelligence, Physical and Black, Kevin and Brown, Noah and Darpinian, James and Dhabalia, Karan and Driess, Danny and Esmail, Adnan and Equi, Michael and Finn, Chelsea and Fusai, Niccolo and others},
  journal={arXiv preprint arXiv:2504.16054},
  year={2025}
}

@article{bjorck2025gr00t,
  title={Gr00t n1: An open foundation model for generalist humanoid robots},
  author={Bjorck, Johan and Casta{\~n}eda, Fernando and Cherniadev, Nikita and Da, Xingye and Ding, Runyu and Fan, Linxi and Fang, Yu and Fox, Dieter and Hu, Fengyuan and Huang, Spencer and others},
  journal={arXiv preprint arXiv:2503.14734},
  year={2025}
}

@article{community2026starvla,
  title={StarVLA: A Lego-like Codebase for Vision-Language-Action Model Developing},
  author={Community, StarVLA},
  journal={arXiv preprint arXiv:2604.05014},
  year={2026}
}

@inproceedings{sun2026vla,
  title={Vla-jepa: Enhancing vision-language-action model with latent world model},
  author={Sun, Jingwen and Zhang, Wenyao and Qi, Zekun and Ren, Shaojie and Liu, Zezhi and Zhu, Hanxin and Sun, Guangzhong and Jin, Xin and Chen, Zhibo},
  booktitle={European Conference on Computer Vision},
  pages={478--497},
  year={2026},
  organization={Springer}
}

@article{lian2026langforce,
  title={Langforce: Bayesian decomposition of vision language action models via latent action queries},
  author={Lian, Shijie and Yu, Bin and Lin, Xiaopeng and Yang, Laurence T and Shen, Zhaolong and Wu, Changti and Miao, Yuzhuo and Huang, Cong and Chen, Kai},
  journal={arXiv preprint arXiv:2601.15197},
  year={2026}
}

@article{wang2026vp,
  title={Vp-vla: Visual prompting as an interface for vision-language-action models},
  author={Wang, Zixuan and Chen, Yuxin and Liu, Yuqi and Ye, Jinhui and Chen, Pengguang and Lu, Changsheng and Liu, Shu and Yu, Bei and Jia, Jiaya},
  journal={arXiv preprint arXiv:2603.22003},
  year={2026}
}

@article{zhong2026dualcot,
  title={Dualcot-vla: Visual-linguistic chain of thought via parallel reasoning for vision-language-action models},
  author={Zhong, Zhide and Li, Junfeng and He, Junjie and Yan, Haodong and Gong, Xin and Zhao, Guanyi and Cai, Yingjie and Gao, Jiantao and Yan, Xu and Liu, Bingbing and others},
  journal={arXiv preprint arXiv:2603.22280},
  year={2026}
}

@article{ye2026starvla,
  title={{StarVLA-$\alpha$}: Reducing Complexity in Vision-Language-Action Systems},
  author={Ye, Jinhui and Gao, Ning and Yang, Senqiao and Zheng, Jinliang and Wang, Zixuan and Chen, Yuxin and Chen, Pengguang and Chen, Yilun and Liu, Shu and Jia, Jiaya},
  journal={arXiv preprint arXiv:2604.11757},
  year={2026}
}

@article{li2026fomovla,
  title={FoMoVLA: Bridging Visual Foresight and Motion Guidance for Vision-Language-Action Models},
  author={Li, Wei and Jia, Peijin and Ma, Yuan and Jiang, Xuefeng and Jiang, Titong and Sun, Sheng and Li, Yujian and Wen, Xin and Hong, Han and Liu, Zhikang and others},
  journal={arXiv preprint arXiv:2607.14739},
  year={2026}
}

@article{wang2026qwen,
  title={Qwen-vla: Unifying vision-language-action modeling across tasks, environments, and robot embodiments},
  author={Wang, Qiuyue and Li, Mingsheng and Guan, Jian and Ye, Jinhui and Xie, Sicheng and Liu, Yitao and Chen, Junhao and Liang, Zhixuan and Zhang, Jie and Hu, Xintong and others},
  journal={arXiv preprint arXiv:2605.30280},
  year={2026}
}

@article{yang2026abot,
  title={Abot-m0: Vla foundation model for robotic manipulation with action manifold learning},
  author={Yang, Yandan and Zeng, Shuang and Lin, Tong and Chang, Xinyuan and Qi, Dekang and Xiao, Junjin and Liu, Haoyun and Chen, Ronghan and Chen, Yuzhi and Huo, Dongjie and others},
  journal={arXiv preprint arXiv:2602.11236},
  year={2026}
}

@article{brohan2023rt,
  title={Rt-2: Vision-language-action models transfer web knowledge to robotic control},
  author={Brohan, Anthony and Brown, Noah and Carbajal, Justice and Chebotar, Yevgen and Chen, Xi and Choromanski, Krzysztof and Ding, Tianli and Driess, Danny and Dubey, Avinava and Finn, Chelsea and others},
  journal={arXiv preprint arXiv:2307.15818},
  year={2023}
}

@article{lee2024behavior,
  title={Behavior generation with latent actions},
  author={Lee, Seungjae and Wang, Yibin and Etukuru, Haritheja and Kim, H Jin and Shafiullah, Nur Muhammad Mahi and Pinto, Lerrel},
  journal={arXiv preprint arXiv:2403.03181},
  year={2024}
}

@article{liu2026oat,
  title={Oat: Ordered action tokenization},
  author={Liu, Chaoqi and Han, Xiaoshen and Gao, Jiawei and Zhao, Yue and Chen, Haonan and Du, Yilun},
  journal={arXiv preprint arXiv:2602.04215},
  year={2026}
}

@article{huang2026mimic,
  title={Mimic intent, not just trajectories},
  author={Huang, Renming and Zeng, Chendong and Tang, Wenjing and Cai, Jintian and Lu, Cewu and Cai, Panpan},
  journal={arXiv preprint arXiv:2602.08602},
  year={2026}
}

@article{kim2024openvla,
  title={Openvla: An open-source vision-language-action model},
  author={Kim, Moo Jin and Pertsch, Karl and Karamcheti, Siddharth and Xiao, Ted and Balakrishna, Ashwin and Nair, Suraj and Rafailov, Rafael and Foster, Ethan and Lam, Grace and Sanketi, Pannag and others},
  journal={arXiv preprint arXiv:2406.09246},
  year={2024}
}

@inproceedings{wang2025vq,
  title={Vq-vla: Improving vision-language-action models via scaling vector-quantized action tokenizers},
  author={Wang, Yating and Zhu, Haoyi and Liu, Mingyu and Yang, Jiange and Fang, Hao-Shu and He, Tong},
  booktitle={2025 IEEE/CVF International Conference on Computer Vision (ICCV)},
  pages={11089--11099},
  year={2025},
  organization={IEEE}
}

@article{liu2025faster,
  title={Faster: Toward efficient autoregressive vision language action modeling via neural action tokenization},
  author={Liu, Yicheng and Zhang, Shiduo and Dong, Zibin and Ye, Baijun and Yuan, Tianyuan and Yu, Xiaopeng and Yin, Linqi and Lu, Chenhao and Shi, Junhao and Yu, Luca Jiang-Tao and others},
  journal={arXiv preprint arXiv:2512.04952},
  year={2025}
}

@article{tian2024visual,
  title={Visual autoregressive modeling: Scalable image generation via next-scale prediction},
  author={Tian, Keyu and Jiang, Yi and Yuan, Zehuan and Peng, Bingyue and Wang, Liwei},
  journal={Advances in neural information processing systems},
  volume={37},
  pages={84839--84865},
  year={2024}
}

@article{liu2023libero,
  title={Libero: Benchmarking knowledge transfer for lifelong robot learning},
  author={Liu, Bo and Zhu, Yifeng and Gao, Chongkai and Feng, Yihao and Liu, Qiang and Zhu, Yuke and Stone, Peter},
  journal={Advances in Neural Information Processing Systems},
  volume={36},
  pages={44776--44791},
  year={2023}
}

@article{nasiriany2024robocasa,
  title={Robocasa: Large-scale simulation of everyday tasks for generalist robots},
  author={Nasiriany, Soroush and Maddukuri, Abhiram and Zhang, Lance and Parikh, Adeet and Lo, Aaron and Joshi, Abhishek and Mandlekar, Ajay and Zhu, Yuke},
  journal={arXiv preprint arXiv:2406.02523},
  year={2024}
}

@article{bai2025qwen3,
  title={Qwen3-vl technical report},
  author={Bai, Shuai and Cai, Yuxuan and Chen, Ruizhe and Chen, Keqin and Chen, Xionghui and Cheng, Zesen and Deng, Lianghao and Ding, Wei and Gao, Chang and Ge, Chunjiang and others},
  journal={arXiv preprint arXiv:2511.21631},
  year={2025}
}

@article{jegou2010product,
  title={Product quantization for nearest neighbor search},
  author={Jegou, Herve and Douze, Matthijs and Schmid, Cordelia},
  journal={IEEE transactions on pattern analysis and machine intelligence},
  volume={33},
  number={1},
  pages={117--128},
  year={2010},
  publisher={IEEE}
}

@article{dong2026actioncodec,
  title={Actioncodec: What makes for good action tokenizers},
  author={Dong, Zibin and Liu, Yicheng and Zhang, Shiduo and Ye, Baijun and Yuan, Yifu and Ni, Fei and Gong, Jingjing and Qiu, Xipeng and Zhao, Hang and Li, Yinchuan and others},
  journal={arXiv preprint arXiv:2602.15397},
  year={2026}
}

@misc{li2024evaluatingrealworldrobotmanipulation,
      title={Evaluating Real-World Robot Manipulation Policies in Simulation}, 
      author={Xuanlin Li and Kyle Hsu and Jiayuan Gu and Karl Pertsch and Oier Mees and Homer Rich Walke and Chuyuan Fu and Ishikaa Lunawat and Isabel Sieh and Sean Kirmani and Sergey Levine and Jiajun Wu and Chelsea Finn and Hao Su and Quan Vuong and Ted Xiao},
      year={2024},
      eprint={2405.05941},
      archivePrefix={arXiv},
      primaryClass={cs.RO},
      url={https://arxiv.org/abs/2405.05941}, 
}

@misc{huang2026criticalintervalmsereliable,
      title={Critical Interval MSE: Toward Reliable Offline Validation for Robot Manipulation Policies}, 
      author={Haoxu Huang and Tongsam Zheng and Yifan Chen and Jiacheng You and Yang Gao},
      year={2026},
      eprint={2606.29898},
      archivePrefix={arXiv},
      primaryClass={cs.RO},
      url={https://arxiv.org/abs/2606.29898}, 
}
\bibliographystyle{iclr2027_conference}

\clearpage

\appendix

\section{Properties of Scale-Matched Trajectory Targets}
\label{app:target_properties}

\begin{proposition}[Optimality of window averaging]
\label{prop:window_averaging}
Let $a_1,\ldots,a_m\in\mathbb{R}^{d_a}$ be the actions within a temporal window, with $m\geq 1$, and let $\mu=\frac{1}{m}\sum_{i=1}^{m}a_i$. Then $\mu$ uniquely minimizes the squared approximation error $\sum_{i=1}^{m}\|a_i-v\|_2^2$ over all constant vectors $v\in\mathbb{R}^{d_a}$.
\end{proposition}

\begin{proof}
Since $\sum_{i=1}^{m}(a_i-\mu)=0$, expanding the squared error gives
\begin{equation}
\sum_{i=1}^{m}\|a_i-v\|_2^2
=\sum_{i=1}^{m}\|a_i-\mu\|_2^2
+m\|\mu-v\|_2^2.
\end{equation}
The first term is independent of $v$, and the second is nonnegative, with equality if and only if $v=\mu$. Thus, the window mean is the unique minimizer.
\end{proof}

\begin{proposition}[Optimality of linear interpolation]
\label{prop:linear_interpolation}
Let $\tau_1<\cdots<\tau_s$ be window centers in a time interval $[a,b]$, and let $\mu_1,\ldots,\mu_s\in\mathbb{R}^{d_a}$ be their corresponding mean actions. Let $f^\star$ be the piecewise linear interpolant through $(\tau_j,\mu_j)$, extended constantly on $[a,\tau_1]$ and $[\tau_s,b]$.

Among all absolutely continuous curves $f:[a,b]\to\mathbb{R}^{d_a}$ with square-integrable derivatives satisfying $f(\tau_j)=\mu_j$, the curve $f^\star$ minimizes
\begin{equation}
\mathcal E(f)
=
\int_a^b \|f'(t)\|_2^2\,dt.
\end{equation}
\end{proposition}

\begin{proof}
For each pair of adjacent window centers, the interpolation constraints and the Cauchy--Schwarz inequality give
\begin{equation}
\int_{\tau_j}^{\tau_{j+1}}\|f'(t)\|_2^2\,dt
\geq
    \frac{
      \left\|\int_{\tau_j}^{\tau_{j+1}}f'(t)\,dt\right\|_2^2
    }{\tau_{j+1}-\tau_j}
    =
    \frac{\|\mu_{j+1}-\mu_j\|_2^2}
    {\tau_{j+1}-\tau_j}.
\end{equation}
The linear interpolant attains equality because its derivative is constant on each such interval. On the two boundary intervals, constant extension attains the minimum derivative energy of zero. Summing these bounds proves that $f^\star$ minimizes $\mathcal E(f)$.

For $s=1$, the constant curve $f^\star(t)=\mu_1$ satisfies the interpolation constraint and attains the minimum energy of zero.
\end{proof}

The discrete trajectory target $T_s(A)$ is obtained by evaluating this continuous interpolant at the original action time points.

\section{Implementation and Training Details}

\subsection{Detailed Experimental Setup}
\label{app:experimental_setup}

\paragraph{LIBERO.} We follow the StarVLA data and evaluation pipeline~\citep{community2026starvla} on the Spatial, Object, Goal, and Long suites of LIBERO~\citep{liu2023libero}. Each suite contains ten tasks with 50 demonstrations per task, totaling 2,000 demonstrations across the four suites. The policy receives a fixed external view and a wrist view, each resized to $224\times224$, together with a language instruction and an eight-dimensional proprioceptive state. Actions are seven-dimensional, comprising end-effector translation and rotation commands and a gripper command. We normalize proprioceptive states and the six arm-action dimensions using the 1st and 99th percentiles of the dataset statistics, while leaving the gripper action unnormalized. Each training sample pairs the current observations with an eight-step action chunk. At evaluation, the policy executes all eight predicted actions before replanning. We conduct 50 trials per task using the benchmark-  provided initial states, totaling 2,000 trials, and report the success rate for each suite and their overall average.

\paragraph{RoboCasa-GR1.} We follow the StarVLA setup on RoboCasa- GR1~\citep{nasiriany2024robocasa,bjorck2025gr00t,ye2026starvla}, which contains 24 tabletop manipulation tasks with 1,000 demonstrations per task. The policy receives a single egocentric RGB view resized to $224\times224$, a language instruction, and the robot's proprioceptive state. Actions are 29-dimensional joint commands covering both arms, both hands, and the waist, and are normalized using dataset min--max statistics. The corresponding 29-dimensional joint state is encoded using sine and cosine functions, yielding a 58-dimensional proprioceptive input. Each training sample pairs the current observations with a 16-step action chunk. At evaluation, the policy executes the first 12 predicted actions before replanning. We conduct 50 trials per task, totaling 1,200 trials, and report the mean success rate across all 24 tasks.

\subsection{Base Model and Training Hyperparameters}
\label{app:base_model_hyperparameters}

\paragraph{Base Model.} We use Qwen3-VL-4B~\citep{bai2025qwen3}, the 4B dense variant of Qwen3-VL, as our pretrained vision-language backbone. It combines a SigLIP2-Large vision encoder, an MLP-based vision-language merger, and a Qwen3 language model. Its DeepStack mechanism injects visual features from multiple encoder layers into the language model. In TrajScale-VLA, the backbone processes camera observations and language instructions, and its output features condition the scale-autoregressive action head together with encoded robot states. During Stage~2, we fine-tune the VLM and the action prediction modules while keeping the action tokenizer frozen.

\paragraph{Stage 1: Action Tokenizer Training.} We train the action tokenizer in two phases: continuous autoencoder initialization followed by residual Product-VQ training with MTR. Both phases use normalized action chunks from the training demonstrations. During autoencoder initialization, quantization is bypassed, and the encoder and decoder are optimized using reconstruction and temporal-difference losses. This provides an initial continuous representation before introducing the discrete bottleneck. Table~\ref{tab:stage1_hyperparameters} summarizes the tokenizer configuration and optimization settings. We describe the complete Stage~1 training procedure below, using RoboCasa-GR1 as an example.

For RoboCasa-GR1, we use complete 16-step windows of 29-dimensional absolute joint actions with per-dimension min--max normalization. We train the continuous autoencoder for 50 epochs using AdamW, a batch size of 512, and a learning rate of $2\times10^{-4}$. The initialization checkpoint minimizes the worst-group mean absolute reconstruction error accumulated during training, where groups are defined by dataset identity and task index. In the verified run, this selects the checkpoint after 50 epochs. We transfer its encoder and decoder weights to the Product-VQ tokenizer and initialize the codebooks from features encoded from 128 minibatches. The features are resampled to the configured temporal scales and pooled into an initialization set. Each product codebook is initialized by randomly sampling the corresponding channel-group features and adding Gaussian noise with standard deviation $10^{-4}$.

We then train the quantized tokenizer for 100 epochs with a batch size of 512 and a constant learning rate of $4\times10^{-5}$. The encoder and decoder remain frozen for the first five epochs while the codebooks adapt; all three components are jointly optimized thereafter. MTR is active from the start of quantized training. Its coefficient is fixed at $0.1$, while the VQ loss coefficient increases linearly to $0.05$ over the first 20 epochs. The temporal-difference coefficient is $0.25$, and the commitment coefficient is $0.2$. Reconstruction, temporal-difference matching, and MTR cover all 29 action dimensions. The tokenizer checkpoint after 100 epochs is frozen and used to generate the offline token labels for Stage~2, producing 496 tokens per action chunk.

Both phases apply task-, trajectory-phase-, and timestep-dependent reconstruction weights. Samples from closing tasks receive a factor of 4, windows starting in the latter half of their valid trajectory-start range receive a factor of 2, and samples meeting both conditions receive an additional factor of 1.25. The resulting base sample weight is capped at 10. The final eight time steps in each action chunk receive a factor of 2. Static task-group weights are proportional to the inverse square root of their sample counts, clipped to $[0.5,2]$ and normalized to unit mean. Adaptive weights are updated from the preceding epoch's task-group MAE relative to the mean group MAE, clipped to $[0.5,3]$ and normalized to unit mean; updates require at least 1,024 samples per group. These weights apply to reconstruction, temporal-difference, and MTR losses, with normalization by the sum of scalar-entry weights. The codebook and commitment losses use their standard unweighted form.

\begin{table}[t]
    \centering
    \small
    \setlength{\tabcolsep}{7pt}
    \caption{Stage~1 configuration and training hyperparameters. AE denotes continuous autoencoder initialization; tokenizer training denotes the subsequent Product-VQ training with MTR.}
    \label{tab:stage1_hyperparameters}
    \begin{tabular}{lcc}
        \toprule
        Hyperparameter & LIBERO & RoboCasa-GR1 \\
        \midrule
        \multicolumn{3}{l}{\textit{Tokenizer configuration}} \\
        Action horizon $H$ & 8 & 16 \\
        Action dimension $d_a$ & 7 & 29 \\
        Temporal scales & $\{1,2,4,8\}$ & $\{1,2,4,8,16\}$ \\
        Latent dimension $d_f$ & 32 & 256 \\
        Product-VQ groups $G$ & 16 & 16 \\
        Codebook size $V$ & 512 & 512 \\
        \midrule
        \multicolumn{3}{l}{\textit{Autoencoder initialization}} \\
        Training epochs & 30 & 50 \\
        Batch size & 256 & 512 \\
        Learning rate & $1\times10^{-4}$ & $2\times10^{-4}$ \\
        \midrule
        \multicolumn{3}{l}{\textit{Product-VQ tokenizer training with MTR}} \\
        Training epochs & 100 & 100 \\
        Batch size & 256 & 512 \\
        Learning rate & $5\times10^{-5}$ & $4\times10^{-5}$ \\
        Initial encoder/decoder freeze (epochs) & 3 & 5 \\
        Temporal-difference weight $\lambda_{\mathrm{vel}}$ & 0.5 & 0.25 \\
        Target VQ weight $\lambda_{\mathrm{vq}}$ & 0.08 & 0.05 \\
        VQ weight warm-up (epochs) & 10 & 20 \\
        MTR weight $\lambda_{\mathrm{mtr}}$ & 0.1 & 0.1 \\
        Commitment coefficient $\beta$ & 0.25 & 0.2 \\
        \midrule
        \multicolumn{3}{l}{\textit{Optimization settings for both phases}} \\
        Optimizer & AdamW & AdamW \\
        Weight decay & $1\times10^{-5}$ & $1\times10^{-5}$ \\
        Gradient clipping norm & 1.0 & 1.0 \\
        \bottomrule
    \end{tabular}
\end{table}

\paragraph{Stage 2: Policy Training.}
After freezing the tokenizer, we train the policy to predict the cached multi-scale action tokens using label-smoothed cross-entropy. We use separate learning rates for the pretrained VLM and the remaining trainable modules, with linear warm-up followed by cosine decay. Table~\ref{tab:stage2_hyperparameters} lists the policy training settings. The effective global batch size is the per-GPU batch size multiplied by the number of GPUs and the gradient accumulation factor.

\begin{table}[t]
    \centering
    \small
    \setlength{\tabcolsep}{7pt}
    \caption{Stage~2 policy training hyperparameters. The action tokenizer remains frozen throughout policy training.}
    \label{tab:stage2_hyperparameters}
    \begin{tabular}{lcc}
        \toprule
        Hyperparameter & LIBERO & RoboCasa-GR1 \\
        \midrule
        Optimizer & AdamW & AdamW \\
        VLM learning rate & $1\times10^{-5}$ & $1\times10^{-5}$ \\
        Learning rate of other modules & $2\times10^{-5}$ & $1\times10^{-4}$ \\
        AdamW $(\beta_1,\beta_2)$ & $(0.9,0.95)$ & $(0.9,0.95)$ \\
        AdamW $\epsilon$ & $1\times10^{-8}$ & $1\times10^{-8}$ \\
        Weight decay & $1\times10^{-8}$ & $1\times10^{-8}$ \\
        Maximum training steps & 50,000 & 100,000 \\
        Learning-rate warm-up steps & 5,000 & 5,000 \\
        Learning-rate schedule & Cosine decay & Cosine decay \\
        Minimum learning rate & $1\times10^{-6}$ & $1\times10^{-6}$ \\
        Batch size per GPU & 16 & 32 \\
        Number of GPUs & 8 & 8 \\
        Gradient accumulation steps & 1 & 2 \\
        Effective global batch size & 128 & 512 \\
        Label smoothing $\varepsilon$ & 0.02 & 0.02 \\
        Gradient clipping norm & 1.0 & 1.0 \\
        \bottomrule
    \end{tabular}
\end{table}

\subsection{Sources of Baseline Results}
\label{app:baseline_results_sources}

\paragraph{LIBERO.} The suite-level results for OpenVLA-OFT, $\pi_0$, $\pi_0$+FAST, StarVLA-FAST, StarVLA-OFT, StarVLA-$\pi$, and StarVLA-GR00T are taken from Table~2 of the StarVLA report~\citep{community2026starvla}. The results for $\pi_{0.5}$, GR00T-N1.6, and StarVLA-$\alpha$ follow Table~1 of the StarVLA-$\alpha$ report~\citep{ye2026starvla}. VLA-JEPA results are taken from Table~1 of its original paper~\citep{sun2026vla}. We compute each LIBERO average as the arithmetic mean of the four reported suite-level success rates, rounded to one decimal place. In particular, this gives 94.2\% for $\pi_0$ and 97.9\% for StarVLA-$\alpha$.

\paragraph{RoboCasa-GR1.} The results for GR00T-N1.6, $\pi_{0.5}$, StarVLA-FAST, StarVLA-OFT, StarVLA-$\pi$, and StarVLA-GR00T are taken from Table~5 of the StarVLA report~\citep{community2026starvla}. The StarVLA-$\alpha$ result is taken from the specialist setting in Table~1 of its report~\citep{ye2026starvla}. Results for LangForce~\citep{lian2026langforce}, VP-VLA~\citep{wang2026vp}, DualCoT- VLA~\citep{zhong2026dualcot}, FoMoVLA~\citep{li2026fomovla}, Qwen-VLA- Instruct~\citep{wang2026qwen}, and ABot-M0~\citep{yang2026abot} are taken from their respective original papers or technical reports. We retain the reported average success rates for this benchmark, including those of the StarVLA variants.

The baseline results follow the training and evaluation settings of their respective sources. Model backbones, pretraining data, and training budgets may therefore differ across methods.

\section{Scale-wise Tokenizer Diagnostics}
\label{app:scale_diagnostics}

\paragraph{Diagnostic Setup.} We conduct a supplementary controlled Stage-1 study on RoboCasa-GR1 to examine how intermediate supervision shapes scale-wise action representations. The OAT-style, MINT-style, and MTR variants share the tokenizer architecture, training data, initialization, and training budget, and differ in their intermediate supervision.  The analysis covers 508 complete action windows from 127 training demonstrations, each containing 16 timesteps and 29 normalized
action dimensions. We encode demonstration actions with the frozen tokenizers and decode cumulative token prefixes.

\begin{figure}[t]
\centering
\includegraphics[width=\linewidth]{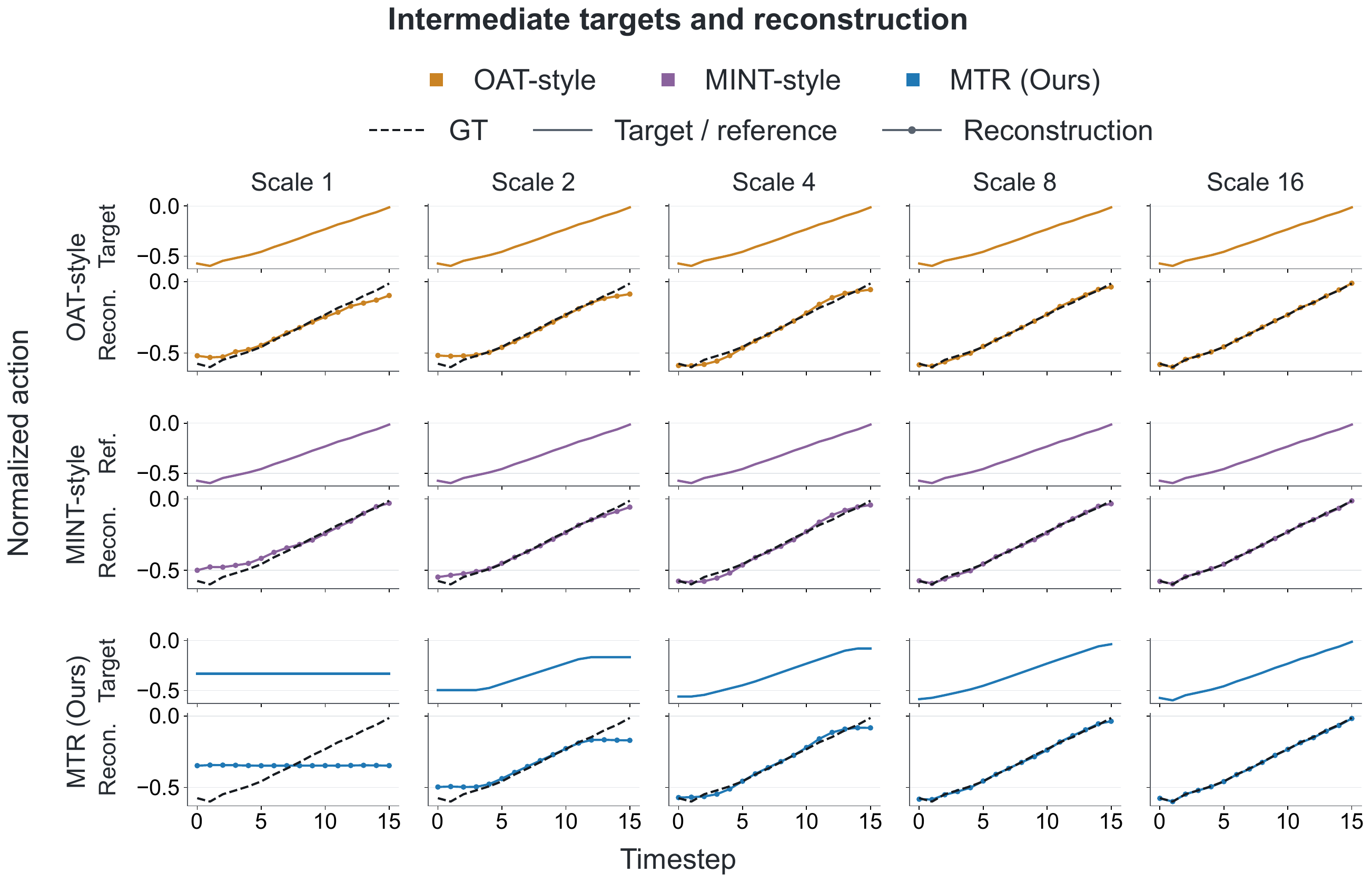}
  \caption{
  \textbf{Intermediate targets and cumulative reconstructions.}
  Each method occupies two rows: the target or its time-domain
  reference above, and the reconstruction with ground truth below.
  Colors identify methods; solid lines indicate targets or
  references, circular markers identify reconstructions, and
  black dashed lines denote ground truth.
  The MINT-style reference corresponds to its full-spectrum
  target and does not imply time-domain supervision.
  All panels share the same sample and axis limits.
  }
\label{fig:prefix_reconstruction}
\end{figure}

\paragraph{Intermediate Targets and Reconstructions.} Figure~\ref{fig:prefix_reconstruction} separates each method's target or target reference from its cumulative reconstruction. MTR constructs a scale-matched target by averaging the original trajectory to the corresponding temporal resolution and linearly interpolating it back to the full action horizon. OAT-style supervision uses the complete trajectory at every intermediate scale. MINT-style supervision compares the full raw DCT-II spectra of the reconstruction and ground truth, with $2/H$ normalization; its displayed time-domain reference is therefore the complete ground-truth trajectory.

All panels use the same action window and action dimension. The window is selected using ground truth alone: its mean temporal variance is closest to the 80th percentile among the sampled windows. We then display the action dimension with the largest temporal variance within that window. This selection does not depend on reconstruction quality.

The visualization illustrates that MTR follows progressively refined trajectory targets, whereas the OAT- and MINT-style variants already approximate the complete trajectory at early scales. This comparison characterizes differences in intermediate representations; proximity to MTR's scale-matched targets is an alignment diagnostic rather than a method-independent measure of reconstruction quality.

\paragraph{Frequency Content of Successive Corrections.} To examine what each additional scale contributes, we analyze the difference between consecutive cumulative reconstructions:
\begin{equation}
\Delta \hat{\mathbf{A}}_s 
=
\hat{\mathbf{A}}_s
-
\hat{\mathbf{A}}_{s/2},
\qquad s \in \{2,4,8,16\}.
\end{equation}
Here, $\hat{\mathbf{A}}_s$ denotes the reconstruction obtained using all token scales up to $s$. For each method, we apply an orthonormal DCT-II along the temporal dimension of these differences and average squared coefficients over sampled windows and action dimensions. Writing the resulting energy at frequency index $k$ as $E_{s,k}$, we visualize,
\begin{equation}
P_{s,k}
=
\frac{E_{s,k}}
     {\sum_{j=1}^{H-1} E_{s,j}},
\qquad k=1,\ldots,H-1,
\end{equation}
where $H=16$. We exclude the DC component to focus on temporal variation. Each heatmap row therefore sums to one, and all methods share the same color scale.

\begin{figure}[!htb]
\centering
\includegraphics[width=\linewidth]{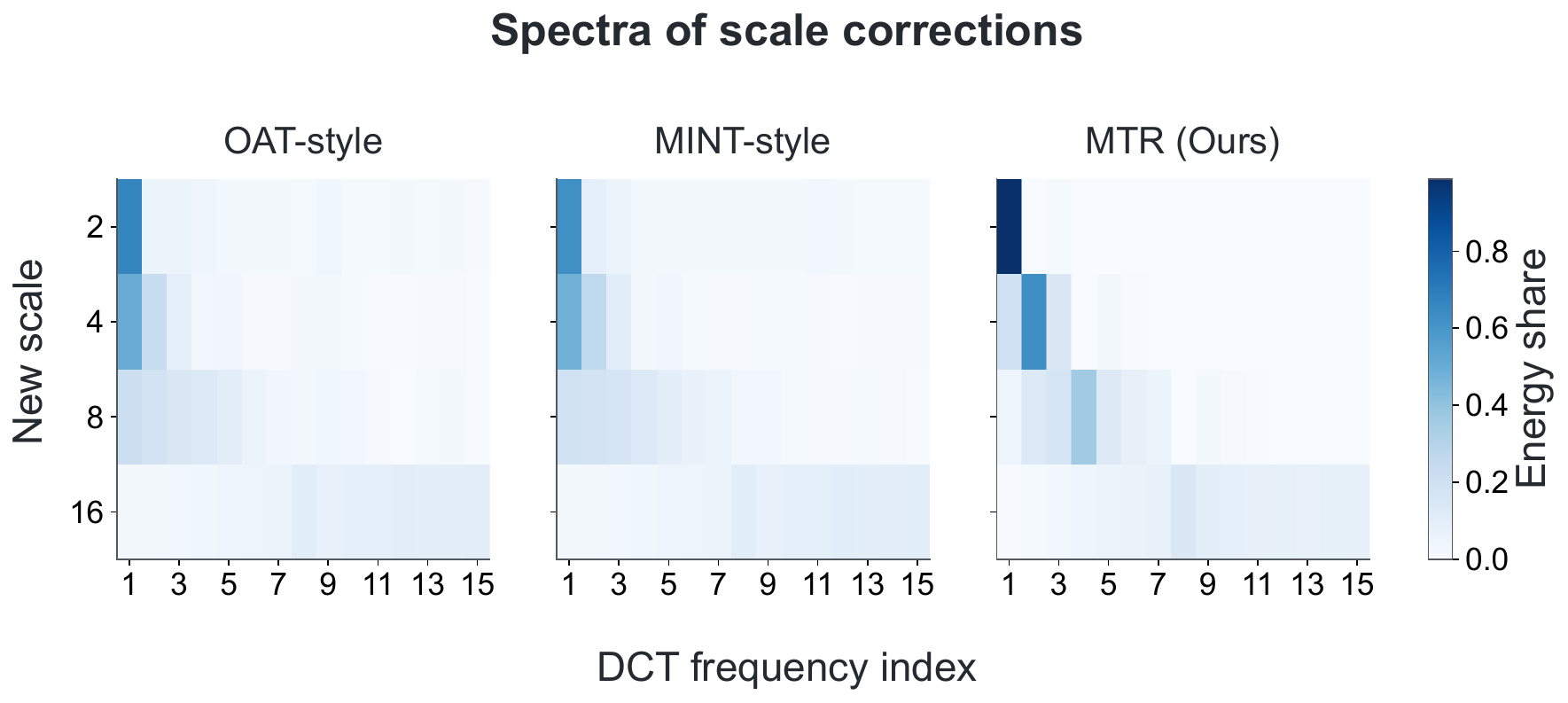}
  \caption{
  \textbf{Frequency content of successive reconstruction increments.}
  Rows correspond to newly added token scales, and columns to
  DCT frequency indices.
  Darker colors indicate a larger fraction of non-DC correction
  energy at a given frequency.
  Energy is aggregated over the same 508 action windows and
  all 29 action dimensions, then normalized independently
  within each row.
  Higher frequency indices represent more rapid temporal variation.
  }
\label{fig:correction_spectrum}
\end{figure}

As shown in Figure~\ref{fig:correction_spectrum}, the peak non-DC frequency in the pooled MTR spectra progresses through $1,2,4,8$ as scales $2,4,8,16$ are added. The corresponding peaks for both OAT-style and MINT-style supervision are $1,1,1,8$. These aggregate patterns are consistent with a clearer coarse-to-fine allocation of temporal structure under MTR, although the frequency bands are not strictly separated. Because the spectra are normalized within each row, they describe relative frequency allocation rather than absolute correction magnitude.

\subsection{\textcolor{revisionred}{
Policy Prediction and Prefix Interventions}}
\label{app:policy_mechanism}

\begin{wraptable}{r}{0.66\textwidth}
  \centering
  \caption{\textcolor{revisionred}{
    Policy prediction and prefix use on RoboCasa-GR1.
    TF accuracies are percentages; all MSE columns are in normalized
    action space ($\times10^{-3}$).
  }}
  \label{tab:policy_mechanism}
  {\color{revisionred}
    \small
    \setlength{\tabcolsep}{2pt}
    \begin{tabularx}{\linewidth}{@{}Xrrrrr@{}}
      \toprule
      Method & TF@1 & TF@2 & FR MSE
        & \shortstack{GT2 only} & \shortstack{GT2 + regen} \\
      \midrule
      w/o MTR & 62.248 & 37.870 & 2.145251 & 2.245905 & 0.579674 \\
      OAT-style & 66.838 & 38.277 & 2.071389 & 2.044022 & 0.279994 \\
      MINT-style & 70.215 & 39.685 & 2.027516 & 2.032551 & 0.264111 \\
      MTR & 76.457 & 40.808 & 1.903602 & 1.864604 & 0.116362 \\
      \bottomrule
    \end{tabularx}
  }
\end{wraptable}

\paragraph{\textcolor{revisionred}{Policy Prediction and Prefix Use.}}
\textcolor{revisionred}{
Reconstruction MSE averages errors across a trajectory, although different
segments can have different effects on task success. Small deviations
during alignment or insertion may cause failure, while larger deviations
in less sensitive segments may have little effect. Similar reconstruction
MSE therefore need not imply similar control success.
We further examine how the learned representations support policy
prediction and prefix use, complementing the token-structure and
prefix-error analyses of ActionCodec~\citep{dong2026actioncodec}.
}

\textcolor{revisionred}{
Table~\ref{tab:policy_mechanism} summarizes the RoboCasa-GR1 results.
TF@$s$ is teacher-forced token accuracy at temporal scale $s$, conditioned
on expert tokens at earlier scales. FR MSE measures action error when
all scales are generated using the policy's own predictions.
GT2 replaces the first two scales ($s=1,2$) with expert tokens:
\emph{only} retains the original later tokens, whereas \emph{+ regen}
regenerates them conditioned on the replaced prefix.
}

\textcolor{revisionred}{
MTR has the highest accuracy at the two coarsest scales and the lowest
FR MSE, which is 11.3\% lower than w/o MTR.
With the same GT2 prefix fixed within each model, regenerating later
scales reduces mean MSE relative to retaining them by 93.8\% for MTR,
compared with 74.2\%, 86.3\%, and 87.0\% for w/o MTR, OAT-style,
and MINT-style, respectively.
This comparison separates the benefit of conditioning later predictions
from direct prefix replacement.
Together, the results link temporal organization to coarse prediction
and subsequent refinement, with lower action error under policy-predicted
tokens, consistent with the control gains in
Table~\ref{tab:supervision}.
Complete results are reported in
Tables~\ref{tab:policy_prediction_full}
and~\ref{tab:prefix_intervention_full}.
}

\paragraph{\textcolor{revisionred}{Policy prediction metrics.}}
\textcolor{revisionred}{
We examine Stage-2 policy prediction on RoboCasa-GR1 at temporal
scales $s\in\{1,2,4,8,16\}$.
Expert tokens are obtained by encoding demonstration actions with each
method's frozen tokenizer.
For TF@$s$, the policy predicts the token group at scale $s$ using expert
tokens at earlier scales as its prefix; the first scale uses only the conditioning input $c$.
FR MSE measures the squared error between demonstrated actions and
decoded actions when all token groups are generated by the policy,
with each scale conditioned on its own earlier predictions.
The error is evaluated in normalized action space.
Final Recon MSE is the tokenizer reconstruction error reported in
Table~\ref{tab:supervision}.
Table~\ref{tab:policy_prediction_full} reports all five scale accuracies
and both action-error measures.
}

\begin{table}[t]
  \centering
  \caption{\textcolor{revisionred}{
    Complete policy prediction and reconstruction results on RoboCasa-GR1.
    TF accuracies are percentages. Recon and FR MSE use the scaling
    factors indicated in the headers.
  }}
  \label{tab:policy_prediction_full}
  {\color{revisionred}
    \small
    \setlength{\tabcolsep}{4pt}
    \begin{tabular}{@{}lrrrrrrr@{}}
      \toprule
      Method & TF@1 & TF@2 & TF@4 & TF@8 & TF@16
        & \shortstack{Recon MSE\\($\times10^{-6}$)}
        & \shortstack{FR MSE\\($\times10^{-3}$)} \\
      \midrule
      w/o MTR & 62.248 & 37.870 & 41.148 & 42.763 & 50.418 & 3.632 & 2.145251 \\
      OAT-style & 66.838 & 38.277 & 39.626 & 43.582 & 52.147 & 5.178 & 2.071389 \\
      MINT-style & 70.215 & 39.685 & 38.194 & 45.137 & 54.762 & 5.127 & 2.027516 \\
      MTR & 76.457 & 40.808 & 35.457 & 46.408 & 56.186 & 3.583 & 1.903602 \\
      \bottomrule
    \end{tabular}
  }
\end{table}

\paragraph{\textcolor{revisionred}{Prefix interventions.}}
\textcolor{revisionred}{
We first generate a complete token sequence using the policy.
For GT1 or GT2, we replace its first one or two scale groups with expert
tokens, respectively. Thus, GT1 replaces scale $s=1$, while GT2 replaces
scales $s=1,2$.
In the \emph{only} condition, later tokens remain as originally predicted.
In the \emph{+ regen} condition, later groups are generated again,
conditioned on the expert prefix and subsequently regenerated groups.
The two conditions therefore share the same expert prefix within each
model and differ in whether the later predictions adapt to it.
We decode each resulting complete token sequence and compute MSE in
normalized action space.
In Table~\ref{tab:prefix_intervention_full}, Normal is the unmodified
free-running result and equals FR MSE in
Table~\ref{tab:policy_prediction_full}.
}

\begin{table}[t]
  \centering
  \caption{\textcolor{revisionred}{
    Complete prefix-intervention results on RoboCasa-GR1.
    All entries are normalized action MSE ($\times10^{-3}$).
    \emph{Only} retains the original later predictions;
    \emph{+ regen} regenerates them using the expert prefix.
  }}
  \label{tab:prefix_intervention_full}
  {\color{revisionred}
    \small
    \setlength{\tabcolsep}{5pt}
    \begin{tabular}{@{}lrrrrr@{}}
      \toprule
      Method & Normal & GT1 + regen & GT2 + regen & GT1 only & GT2 only \\
      \midrule
      w/o MTR & 2.145251 & 1.557428 & 0.579674 & 2.439103 & 2.245905 \\
      OAT-style & 2.071389 & 1.336075 & 0.279994 & 2.279877 & 2.044022 \\
      MINT-style & 2.027516 & 1.188172 & 0.264111 & 2.205868 & 2.032551 \\
      MTR & 1.903602 & 0.203796 & 0.116362 & 1.913811 & 1.864604 \\
      \bottomrule
    \end{tabular}
  }
\end{table}

\subsection{\textcolor{revisionred}{Effect of Target Construction}}
\label{app:target_construction}

\textcolor{revisionred}{
Table~\ref{tab:supervision} compares intermediate supervision strategies.
To examine the construction itself, we retain scale-matched supervision
and vary the target operator in Eq.~\ref{eq:scale_matched_targets}.
AvgPool + nearest keeps the same window means but replaces linear
interpolation with nearest-neighbor upsampling.
Low-pass DCT retains the first $s_k$ temporal DCT coefficients,
including DC, for each action dimension, sets the others to zero,
and applies the inverse transform.
Unlike MINT-style full-spectrum supervision, this defines a different
low-pass trajectory target at each scale.
All other settings in both training stages and the final full-trajectory
target remain unchanged.
}

\begin{table}[!ht]
  \centering
  \caption{\textcolor{revisionred}{
    Effect of target construction.
    Success rates (\%) on both benchmarks; higher is better.
  }}
  \label{tab:target_construction}
  {\color{revisionred}
    \small
    \setlength{\tabcolsep}{8pt}
    \begin{tabular}{@{}lrr@{}}
      \toprule
      Target & LIBERO & RoboCasa-GR1 \\
      \midrule
      AvgPool + linear (MTR) & 98.4 & 59.8 \\
      AvgPool + nearest & 98.0 & 57.9 \\
      Low-pass DCT & 97.4 & 58.2 \\
      \bottomrule
    \end{tabular}
  }
\end{table}

\textcolor{revisionred}{
Both alternatives outperform w/o MTR (96.2\% on LIBERO and 50.8\% on
RoboCasa-GR1), supporting scale-matched supervision beyond our default
construction.
AvgPool + linear performs best among the tested constructions
(Table~\ref{tab:target_construction}), with an additional 1.9 and
1.6 percentage points on RoboCasa-GR1 over nearest and DCT, respectively.
Nearest upsampling can introduce abrupt transitions, while DCT uses
a global temporal basis.
Local motion summaries connected by gradual transitions may help
explain the advantage of AvgPool + linear.
}

\subsection{\textcolor{revisionred}{Additional Policy Analyses}}
\label{app:additional_policy_analyses}

\paragraph{\textcolor{revisionred}{Coarse context and refinement.}}
\textcolor{revisionred}{
Coarse prediction remains important.
With an expert first-scale prefix and regenerated later groups,
MTR's action MSE decreases from 1.904 to 0.204, whereas the other
variants retain errors of 1.188--1.557
(Table~\ref{tab:prefix_intervention_full}; all values in
$\times10^{-3}$).
Replacing the first-scale tokens while retaining the original later
groups instead gives an MSE of 1.914.
Thus, the approximately 89\% reduction reflects the joint effect
of correcting the prefix and adapting subsequent predictions,
rather than an independent first-scale error contribution.
These results are consistent with scale-matched targets giving
coarse representations clearer roles and making subsequent
refinement more consistent across demonstrations.
}

\paragraph{\textcolor{revisionred}{Closed-loop prefix decoding.}}
\textcolor{revisionred}{
We evaluate the same trained MTR policy on RoboCasa-GR1 using
progressively longer cumulative token prefixes for action decoding.
Every condition runs all five prediction rounds; only the cumulative
representation passed to the action decoder changes.
Initial states and execution settings are matched.
Each decoded prefix produces a complete 16-step action chunk,
of which the first 12 actions are executed before replanning.
}

\begin{table}[!ht]
  \centering
  \caption{\textcolor{revisionred}{
    Closed-loop success on RoboCasa-GR1 (\%) using different
    cumulative scale prefixes for action decoding.
    All conditions retain all five token-prediction rounds.
  }}
  \label{tab:closed_loop_prefix_decoding}
  {\color{revisionred}
    \small
    \setlength{\tabcolsep}{6pt}
    \begin{tabular}{@{}lrrrrr@{}}
      \toprule
      Decoded scales
        & $\{1\}$
        & $\{1,2\}$
        & $\{1,2,4\}$
        & $\{1,2,4,8\}$
        & $\{1,2,4,8,16\}$ \\
      \midrule
      Success (\%) & 53.4 & 56.7 & 57.9 & 58.3 & 59.8 \\
      \bottomrule
    \end{tabular}
  }
\end{table}

\textcolor{revisionred}{
Using all scales improves success by 6.4 percentage points over
decoding only the first scale
(Table~\ref{tab:closed_loop_prefix_decoding}).
This supports a useful role for finer-scale predictions during
closed-loop execution with policy-predicted prefixes.
It does not establish that later scales can generally repair
incorrect coarse predictions.
}

\paragraph{\textcolor{revisionred}{Phase-wise action errors.}}
\textcolor{revisionred}{
Offline action MSE can poorly predict real-robot success
\citep{li2024evaluatingrealworldrobotmanipulation}.
Whole-trajectory averages can be dominated by less sensitive
transition motion, obscuring brief alignment and contact phases
where small deviations can cause failure
\citep{huang2026criticalintervalmsereliable}.
Here, task-critical phases refer to intervals in which small
action errors can cause task failure.
We therefore partition the offline FR errors reported in
Table~\ref{tab:policy_prediction_full}, using 768 complete
16-step windows from 192 training demonstrations across
24 RoboCasa-GR1 tasks.
We identify grasp, task-relevant contact, and release events
from expert states. For each task, we rank the sampled
timesteps by their temporal distance to the nearest such
event within the same demonstration. We designate the closest
15\% of timesteps as task-critical and the remaining 85\%
as non-critical.
All methods use the same observations, expert actions, normalization,
and phase masks, whose definition is independent of model predictions.
Each policy predicts all scales using its own earlier tokens.
We compare decoded actions with expert actions in normalized action space.
For each task, we compute overall, critical-phase, and remaining-phase
MSE separately, normalizing each mean by the number of action entries
in its corresponding group.
We then average each of the three metrics equally across the 24 tasks,
so each task has the same weight regardless of its phase durations.
}

\begin{table}[!ht]
  \centering
  \caption{\textcolor{revisionred}{
    Phase-wise normalized action MSE on RoboCasa-GR1.
    All MSE values are in $\times10^{-3}$.
    Success rates (\%) are the closed-loop results reported in
    Table~\ref{tab:supervision}.
  }}
  \label{tab:critical_phase_errors}
  {\color{revisionred}
    \small
    \setlength{\tabcolsep}{6pt}
    \begin{tabular}{@{}lrrrr@{}}
      \toprule
      Method
        & Overall FR MSE
        & Critical-phase MSE
        & Remaining MSE
        & Success (\%) \\
      \midrule
      w/o MTR
        & 2.145251 & 4.102017 & 1.799939 & 50.8 \\
      OAT-style
        & 2.071389 & 3.627127 & 1.796847 & 51.6 \\
      MINT-style
        & 2.027516 & 3.794348 & 1.715722 & 53.3 \\
      MTR
        & 1.903602 & 2.563469 & 1.787155 & 59.8 \\
      \bottomrule
    \end{tabular}
  }
\end{table}

\textcolor{revisionred}{
Compared with MINT-style, MTR reduces overall FR MSE by 6.1\%
and critical-phase MSE by 32.4\%, while its remaining-phase
error is slightly higher
(Table~\ref{tab:critical_phase_errors}).
Thus, the global average conceals a larger improvement during
interactions requiring precise control.
This pattern helps explain why similar overall action errors can
accompany different closed-loop success rates.
}

\paragraph{\textcolor{revisionred}{Action-generation architecture.}}
\textcolor{revisionred}{
During early development, we also explored generating all action
tokens directly with the VLM, retaining parallel prediction within
each scale.
Both variants use the same VLM backbone, frozen action tokenizer,
training data and budget, evaluation protocol, and latency
measurement setup.
Table~\ref{tab:action_generation_architecture} compares their success
rates and batch-one inference latencies on an H100.
}

\begin{table}[!ht]
  \centering
  \caption{\textcolor{revisionred}{
    Direct VLM generation versus a separate action head.
    Success rates are percentages; latency is measured in
    milliseconds per action chunk.
  }}
  \label{tab:action_generation_architecture}
  {\color{revisionred}
    \small
    \setlength{\tabcolsep}{6pt}
    \begin{tabular}{@{}lrrrr@{}}
      \toprule
      & \multicolumn{2}{c}{Success (\%)}
      & \multicolumn{2}{c}{Latency (ms/chunk)} \\
      \cmidrule(lr){2-3}
      \cmidrule(lr){4-5}
      Method
        & LIBERO & RoboCasa-GR1
        & LIBERO & RoboCasa-GR1 \\
      \midrule
      VLM generation at all scales
        & 98.2 & 59.4 & 176.44 & 214.25 \\
      VLM + separate action head
        & 98.4 & 59.8 & 73.61 & 78.58 \\
      \bottomrule
    \end{tabular}
  }
\end{table}

\textcolor{revisionred}{
The separate head achieves similar success while being
2.40$\times$ and 2.73$\times$ faster on LIBERO and RoboCasa-GR1,
respectively.
It reuses the VLM representations across action-generation rounds.
Direct VLM generation can also cache earlier context, but new action
queries still pass through the VLM's attention and feed-forward
layers, making each round more expensive.
The similar success rates may reflect the joint fine-tuning of
the VLM and action head: the action loss trains the VLM to extract
task-relevant information that the smaller head can map to action tokens.
These results motivated our choice of a separate action head.
}

\section{Real-World Experimental Details}

\subsection{Real-World Hardware and Task Details}
\label{sec:hardware_task}

\begin{figure}[t]
  \centering
  \includegraphics[width=\linewidth]{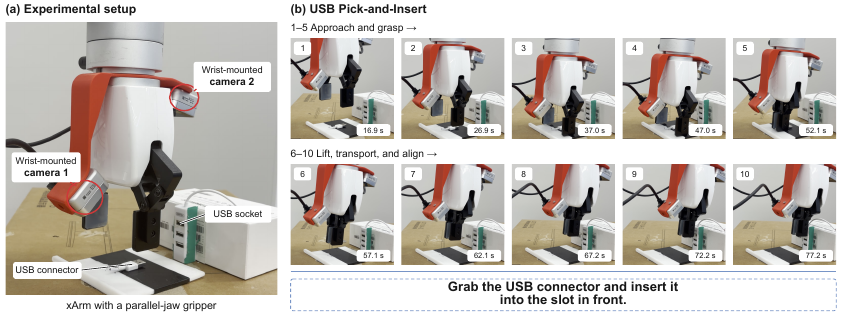}
  \caption{\textbf{Real-world experimental setting.}
  (a) An xArm manipulator equipped with a parallel-jaw gripper and two
  wrist-mounted RGB cameras.
  (b) Ten keyframes from a single USB Pick-and-Insert recording, ordered
  from left to right across the top row and then the bottom row, showing
  approach, grasping, lifting, transport, and alignment with the target
  USB socket.}
  \label{fig:real_world_setting}
\end{figure}

\paragraph{Hardware Setup.} We conduct real-world experiments using an xArm manipulator equipped with a parallel-jaw gripper, as shown in Figure~\ref{fig:real_world_setting}(a). Two wrist-mounted RGB cameras provide complementary observations of the grasping region and the target USB socket; their mounting locations are highlighted in the figure. Both image streams are stored at a resolution of $160\times160$ pixels in the demonstration dataset. Actions are seven-dimensional, comprising three end-effector translation increments, three rotation increments, and one gripper command.

\paragraph{USB Pick-and-Insert Task.} The workspace contains a USB connector resting on a tabletop platform and a USB socket mounted on a fixed support, both identified in Figure~\ref{fig:real_world_setting}(a). The language instruction is ``Grab the USB connector and insert it into the slot in front.'' The robot must approach and grasp the connector, lift it from the platform, and transport it toward the socket before adjusting its position and orientation for insertion. Figure~\ref{fig:real_world_setting}(b) illustrates this progression through ten keyframes from a single external-view recording: frames 1--5 show approach and grasping, while frames 6--10 show lifting, transport, and alignment with the socket. This task combines reaching and object transport with precise local alignment, since small positional or angular errors can prevent insertion. A trial is successful only if the robot grasps the connector and fully inserts it into the socket without human intervention.

\subsection{Demonstration Collection and Training}
\label{app:real_data_training}

\paragraph{Demonstration Collection.} We collect 720 demonstrations of USB Pick-and-Insert through VR teleoperation. The operator controls the robot to approach and grasp the connector, transport it toward the socket, and complete the alignment and insertion. The dataset contains 116,298 recorded time steps at 10\,Hz, corresponding to approximately 3.23 hours of demonstration data. Each demonstration includes RGB observations from both wrist-mounted cameras, robot states, and seven-dimensional actions. All 720 demonstrations are used for training.

\paragraph{Training Procedure.} We follow the same two-stage training procedure as in the simulation experiments. In Stage~1, we initialize the action encoder and decoder through continuous autoencoder training, then train the residual Product- VQ tokenizer with MTR. In Stage~2, we freeze the tokenizer and precompute multi-scale token labels for the demonstrated action chunks. We then fine-tune the Qwen3-VL-4B backbone and the scale-autoregressive prediction head using label-smoothed cross-entropy with ground-truth token groups from preceding scales as context.

\paragraph{Hyperparameters.} For the real-world configuration, we use an action horizon of $H=8$ with temporal scales $\{1,2,4,8\}$. Following the LIBERO tokenizer configuration, we set the latent dimension to 32 and use 16 Product-VQ groups with 512 entries per codebook. The loss coefficients are $\lambda_{\mathrm{vel}}=0.5$, $\lambda_{\mathrm{vq}}=0.08$, and $\lambda_{\mathrm{mtr}}=0.1$, with commitment coefficient $\beta=0.25$. During quantized tokenizer training, the encoder and decoder are frozen for the first three epochs, and the VQ loss coefficient is linearly increased to its target value over the first ten epochs. Table~\ref{tab:real_training_hyperparameters} lists the optimization settings; batch sizes denote effective global batch sizes.

\begin{table}[t]
  \centering
  \small
  \setlength{\tabcolsep}{5pt}
  \renewcommand{\arraystretch}{1.10}
  \caption{Training hyperparameters for the real-world
  experiments. AE denotes continuous autoencoder initialization, and
  VQ+MTR denotes subsequent quantized tokenizer training.}
  \label{tab:real_training_hyperparameters}
  \begin{tabular}{lccc}
      \toprule
      Hyperparameter & Stage~1: AE & Stage~1: VQ+MTR & Stage~2: Policy
      \\
      \midrule
      Training budget & 30 epochs & 100 epochs & 10,000 steps \\
      Global batch size & 256 & 256 & 64 \\
      Optimizer & AdamW & AdamW & AdamW \\
      VLM learning rate & --- & --- & $1\times10^{-5}$ \\
      Other modules' learning rate & $1\times10^{-4}$ &
      $5\times10^{-5}$ & $2\times10^{-5}$ \\
      AdamW $(\beta_1,\beta_2)$ & $(0.9,0.999)$ & $(0.9,0.999)$ &
      $(0.9,0.95)$ \\
      AdamW $\epsilon$ & $1\times10^{-8}$ & $1\times10^{-8}$ &
      $1\times10^{-8}$ \\
      Weight decay & $1\times10^{-5}$ & $1\times10^{-5}$ &
      $1\times10^{-8}$ \\
      Learning-rate warm-up & --- & --- & 500 steps \\
      Learning-rate schedule & Constant & Constant & Cosine decay \\
      Minimum learning rate & --- & --- & $1\times10^{-6}$ \\
      Gradient clipping norm & 1.0 & 1.0 & 1.0 \\
      Label smoothing & --- & --- & 0.02 \\
      \bottomrule
  \end{tabular}
\end{table}

\subsection{Real-World Evaluation Protocol}
\label{app:real_world_evaluation}

\paragraph{In-Distribution Evaluation.} ID trials use initial connector and socket configurations within the demonstration distribution. We evaluate each method over 30 trials, using the same initial layouts across methods. The robot must complete the entire USB Pick-and-Insert task, including grasping the connector, transporting it toward the socket, and aligning it for insertion.

\paragraph{Out-of-Distribution Evaluation.} OOD trials vary the initial placement of the connector and socket beyond the demonstrated configurations. The connector is displaced laterally by up to $3\,\mathrm{cm}$ to either side of its nominal position and rotated by up to $30^\circ$ clockwise or counterclockwise. The socket position is randomized within a $3\,\mathrm{cm}\times3\,\mathrm{cm}$ planar region. Each method is evaluated over 30 trials using the same initial layouts.

\paragraph{Success Criterion.} We apply the same binary success criterion under both conditions. A trial is successful only if the robot grasps the connector and fully inserts it into the target socket without human intervention. Successful transport, contact with the socket, or partial insertion alone does not count as success. Trials that require human assistance are counted as failures.

\subsection{Detailed Results and Representative Rollouts}
\label{app:real_world_rollouts}

\begin{figure*}[hb]
      \centering
      \includegraphics[width=\textwidth]{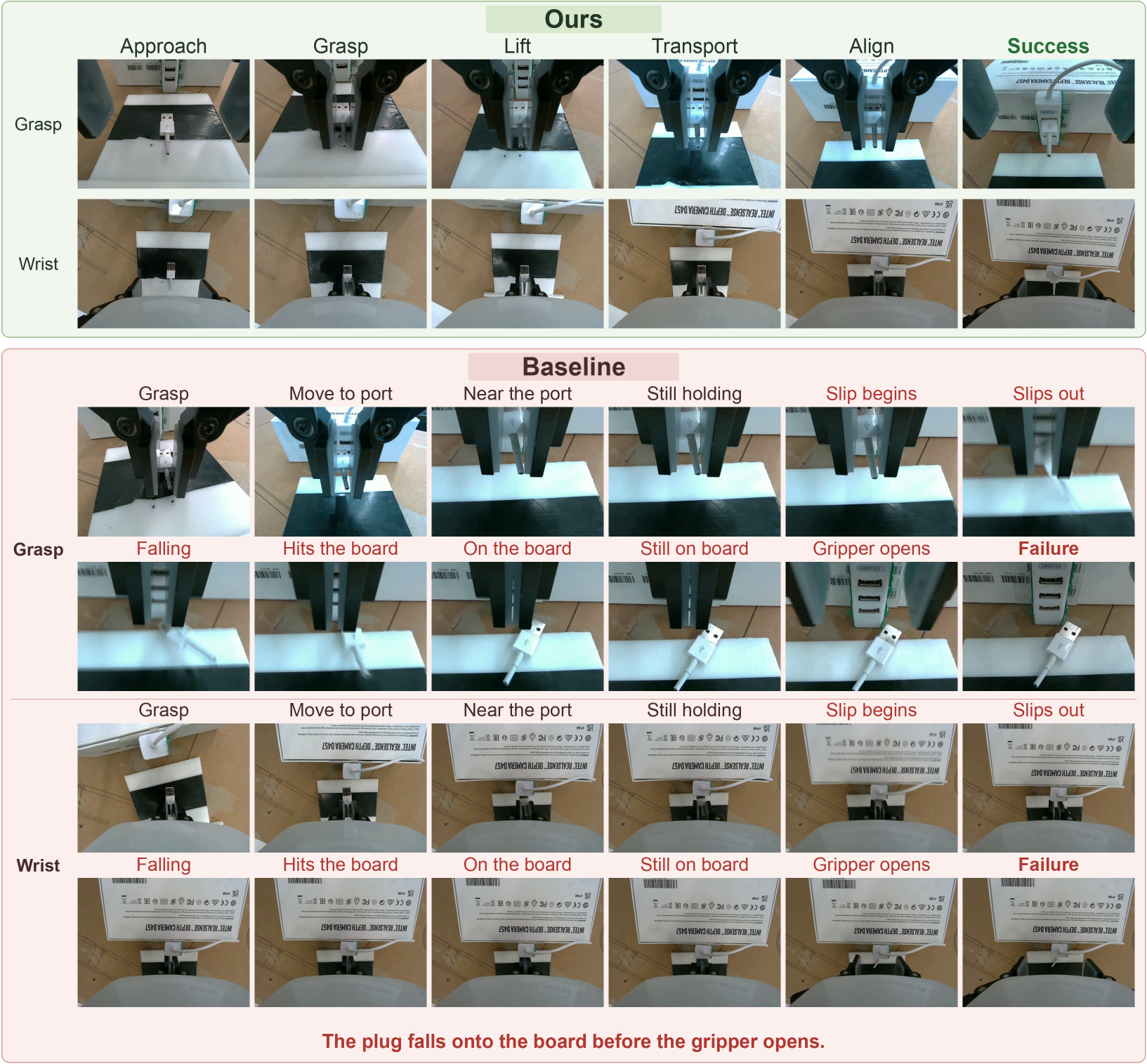}
      \caption{\textbf{Qualitative comparison of real-world USB insertion.}
      Gripper and wrist camera views show a successful rollout of our
      method
      and a failed rollout of the baseline. Our method completes the
      insertion,
      whereas the baseline loses its grasp on the USB plug, which falls
      onto
      the platform before the gripper opens. Additional keyframes highlight
      the baseline's failure process.}
      \label{fig:real_world_rollouts}
  \end{figure*}

\paragraph{Representative Behaviors.} Figure~\ref{fig:real_world_rollouts} shows a successful TrajScale-VLA rollout and a failed baseline rollout from two camera views. TrajScale- VLA grasps the connector, lifts it from the platform, and transports it toward the socket while retaining the grasp. It then aligns and inserts the connector, which remains in the socket after the gripper opens. The baseline also grasps the connector and brings it near the socket, but does not fully align it with the opening. During the insertion attempt, the misaligned connector is pushed out of the gripper upon contact with the socket and falls onto the platform. The gripper opens only after the connector has fallen. The failure therefore occurs at the transition from approach to precise insertion.

\paragraph{Relation to Trajectory Supervision.} Our OAT-style and MINT-style comparisons use a shared tokenizer and policy backbone, with different supervision for intermediate reconstructions. OAT trains variable-length token prefixes to reconstruct the same full-resolution action chunk~\citep{liu2026oat}, while MINT supervises cumulative reconstructions against the full action spectrum~\citep{huang2026mimic}. Both encourage progressive refinement, but neither assigns a distinct temporal-resolution target to each cumulative reconstruction. MTR instead supervises each intermediate reconstruction with a trajectory obtained by temporal pooling and interpolation at its corresponding scale. This gives coarse representations an explicit target for the overall motion within each action chunk, while progressively finer targets introduce more localized action variations.

This failure highlights the need to preserve fine alignment adjustments alongside the overall approach motion. Even when grasping and transport succeed, a small positional or angular mismatch can prevent entry into the socket and cause the connector to be dislodged during the insertion attempt. MTR explicitly supervises the overall motion at coarse temporal resolutions and progressively introduces more localized variations at finer scales. This organization may help the policy retain the small translational and rotational adjustments needed to align the connector before insertion. The successful alignment and insertion achieved by TrajScale-VLA in this rollout are consistent with this intended role of trajectory-aligned supervision.

\end{document}